\documentclass[10pt,twocolumn,letterpaper]{article}
\usepackage[pagenumbers]{cvpr}
\usepackage{iftex}
\ifXeTeX
  \usepackage[no-math]{fontspec}
\fi

\usepackage{array}
\usepackage{colortbl}
\usepackage{multirow}
\usepackage{placeins}

\usepackage{tikz}
\usetikzlibrary{patterns.meta,tikzmark}
\providecolor{OPSDModelGray}{HTML}{F4F5F6}
\providecolor{OPSDBenchGray}{HTML}{F5F3F2}
\providecolor{OPSDBestBG}{HTML}{FBE6E0}
\providecolor{OPSDSecondBG}{HTML}{FDF3F0}
\providecommand{\OPSDBestCell}[1]{\cellcolor{OPSDBestBG}\textbf{#1}}
\providecommand{\OPSDSecondCell}[1]{\cellcolor{OPSDSecondBG}\underline{#1}}
\DeclareRobustCommand{\OPSDCaptionKey}[2]{%
  \begingroup\setlength{\fboxsep}{0pt}%
  \colorbox{#1}{\hspace{1.2pt}\strut#2\hspace{1.2pt}}%
  \endgroup}
\providecommand{\OPSDBenchName}[1]{%
  \textbf{\textsc{\ifXeTeX\addfontfeatures{LetterSpace=1.5}\fi #1}}}
\newlength{\OPSDMethodWidth}
\newlength{\OPSDNumberWidth}
\newlength{\OPSDWideNumberWidth}
\makeatletter
\providecommand{\OPSDBenchHeader}[3]{%
  \tikzmark{opsd-#1-left}%
  \begin{tikzpicture}[remember picture,overlay]
    \path[pattern={Lines[angle=45,distance=4.5pt,line width=0.9pt]},
          pattern color=white]
      ([xshift=\dimexpr.3pt-\tabcolsep\relax,yshift=-\dp\@arstrutbox]pic cs:opsd-#1-left)
      rectangle ([xshift=\dimexpr\tabcolsep-.3pt\relax,yshift=\ht\@arstrutbox]pic cs:opsd-#1-right);
  \end{tikzpicture}%
  \hskip0pt plus.5fill\strut
  \makebox[0pt][c]{{\fontsize{8}{10.5}\selectfont\OPSDBenchName{#2}%
    \raisebox{2.3pt}[0pt][0pt]{{\fontsize{6}{6}\selectfont\cite{#3}}}}}%
  \hskip0pt plus.5fill
  \tikzmark{opsd-#1-right}%
  \hskip0pt plus-1fill\kern0pt%
}
\providecommand{\OPSDBenchSeparators}{%
  \begin{tikzpicture}[remember picture,overlay]
    \foreach \bench in {alf,qa}{%
      \draw[black!45,line width=.35pt,line cap=butt]
        ([xshift=\tabcolsep,yshift=\dimexpr\ht\@arstrutbox-2pt\relax]pic cs:opsd-\bench-right)
        -- ([xshift=\tabcolsep,yshift=\dimexpr-\ht\@arstrutbox-2\dp\@arstrutbox-\cmidrulewidth+2pt\relax]pic cs:opsd-\bench-right);
    }
  \end{tikzpicture}%
}
\makeatother

\usepackage{fontawesome5}

\definecolor{cvprblue}{rgb}{0.21,0.49,0.74}
\usepackage[pagebackref,breaklinks,colorlinks,allcolors=cvprblue]{hyperref}
\hypersetup{pdftitle={When Teachers Follow Student Errors: Restoring Action-Level Self-Distillation},pdfauthor={Lei Ye, Hao Chen, Yichen Zhang, Yonggang Qi}}

\def\confName{CVPR}
\def\confYear{2027}
\title{When Teachers Follow Student Errors:\\Restoring Action-Level Self-Distillation}
\newcommand{\correspondingmark}{%
  \faEnvelope
  }
\author{%
  Lei Ye\textsuperscript{1,*}\qquad
  Hao Chen\textsuperscript{2,*}\qquad
  Yichen Zhang\textsuperscript{2}\qquad
  Yonggang Qi\textsuperscript{1,\correspondingmark}\\[-1pt]
  \textsuperscript{1}Beijing University of Posts and Telecommunications\qquad
  \textsuperscript{2}Tsinghua University\\[-1pt]
  {\small \textsuperscript{*}Equal contribution.\qquad
          \correspondingmark\ Corresponding author.}%
}

\begin{document}
\raggedbottom

\maketitle
\begin{abstract}
On-policy self-distillation uses privileged training-time information to guide agents on their own trajectories, yet the teacher must evaluate each action through reasoning already generated by the student. We identify \emph{reasoning-induced action lock-in}: erroneous reasoning biases both the student's action selection and the teacher's judgment, limiting the corrective influence of that information. Our diagnostics show a much smaller teacher--student score gap at action positions than at reasoning positions, while paired prefix comparisons show that erroneous reasoning reduces the teacher's preference for the reference action. To address this problem, we propose ReActOPSD, which teaches agents both when to reconsider and how to generate an appropriate next action while retaining the existing reasoning. The first stage jointly trains reconsideration decisions and action continuations, teaching the model to follow erroneous reasoning with a reconsideration marker and a reference action. The second stage strengthens this behavior on autonomously collected trajectories: after interaction, the policy's reconsideration markers identify decisions for which the teacher receives additional local hindsight hints. The marker thus connects action recovery during interaction with targeted teacher guidance during training, without supplying hints to the policy during sampling.
Experiments with fixed erroneous prefixes show improved action recovery under forced reconsideration.
With Qwen2.5-1.5B, ReActOPSD reaches $90.71\%$ success on ALFWorld, exceeding GRPO+OPSD by $20.71$ percentage points.
It also achieves $71.43\%$ success on WebShop and $35.89\%$ mean exact-match accuracy on Search-QA.
Task-specific adaptations achieve $83.33\%$ success on EmbodiedBench Navigation and a KScore of $49.23\%$ on GenEvolve-Bench.
Code is available at \href{https://leiye302.github.io/ReActOPSD-Project-Page/}{\mbox{leiye302.github.io/ReActOPSD-Project-Page/}}.
\par
\end{abstract}

\section{Introduction}

\begin{figure}[t]
    \centering
    \includegraphics[width=\linewidth]{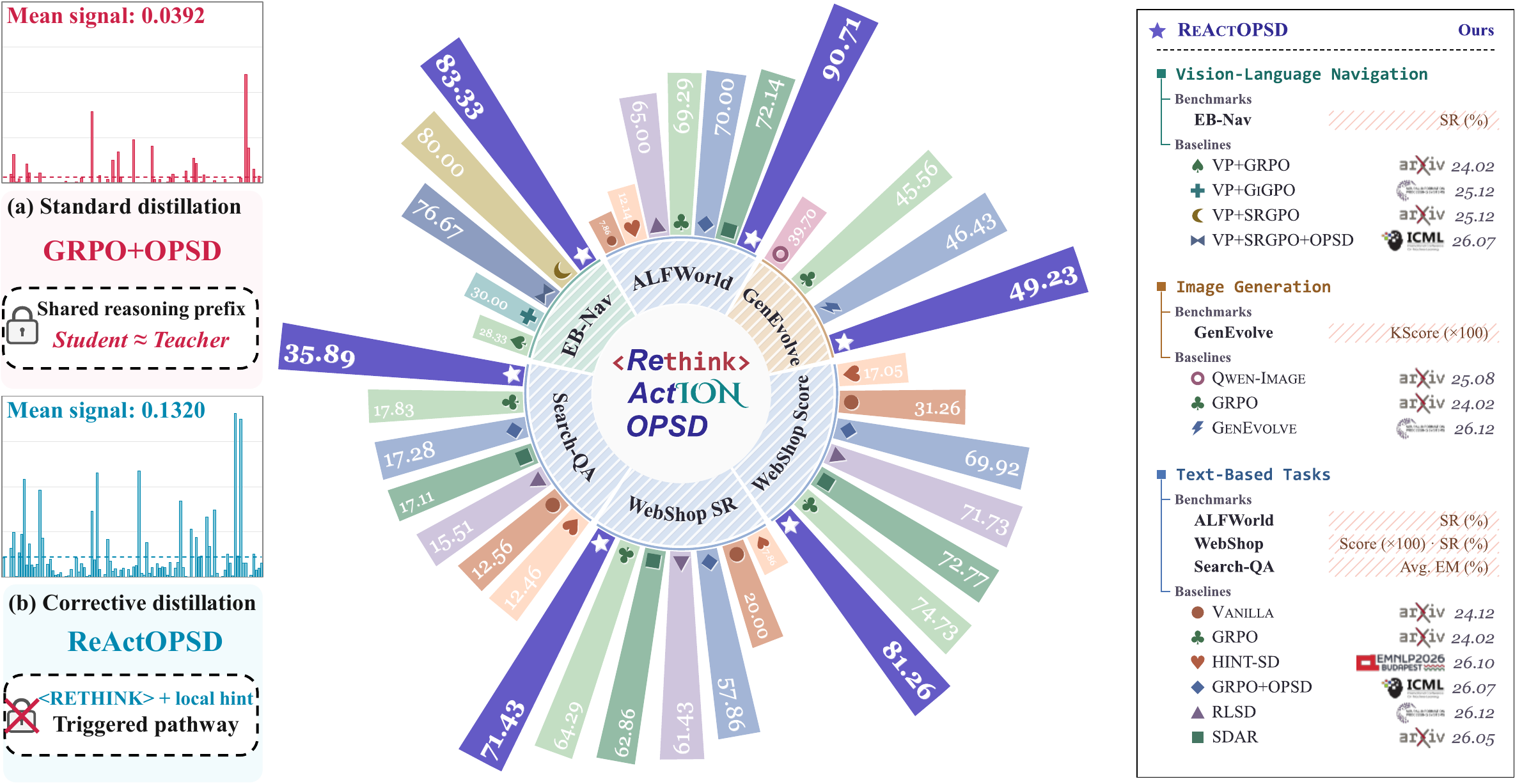}
    \caption{\textbf{Reasoning-induced action lock-in and ReActOPSD.}
    Left: Reconsideration and local teacher hints target action lock-in without rewriting reasoning. Score gaps compare separate sets of 100 decisions; ReActOPSD decisions are naturally triggered and hint-enriched.
    Right: Performance across ALFWorld, WebShop, Search-QA (Qwen2.5-1.5B-Instruct), EmbodiedBench Navigation, and GenEvolve-Bench (task-specific backbones). Bar lengths follow sector-specific scales; KScore is multiplied by 100.}
    \label{fig:teaser}
\end{figure}

\leavevmode\begingroup\clubpenalty=0\relax
On-policy self-distillation (OPSD) uses the same model as both student and teacher: the student generates its own trajectories, while the teacher receives additional training-time information to provide token-level guidance~\cite{OPSD,SDPO}.
For interactive agents, this information can include task skills or hindsight feedback, helping the model learn from more than sparse task rewards~\cite{SDAR,HINT-SD,AHEAD}.
However, the teacher scores each token using the same generated prefix as the student~\cite{OPD}.
Consequently, when the student has already gone wrong, the teacher must judge what comes next in the context of that mistake.
Recent work shows that such erroneous prefixes can bias teacher predictions and weaken distillation supervision, a problem known as prefix failure~\cite{TRD,xin2026agreementtrap,OPD-Aha}.\par\endgroup

We examine this problem in reasoning--action tasks: erroneous reasoning may bias both an agent's next executable action and the teacher's judgment of that action.
Our diagnostics show that (i) the mean absolute teacher--student log-probability gap for sampled action content is only approximately $1/6.8$ of that for reasoning content (\cref{fig:prefix-diagnostics}), (ii) paired comparisons with the interaction history held fixed further show that erroneous reasoning reduces the teacher's preference for the reference action.
These findings reveal a \emph{reasoning-induced action lock-in} issue, i.e., the reasoning that leads the student toward a mistaken action also limits the teacher's corrective influence (\cref{fig:teaser}).
Beyond supervision along reasoning trajectories studied in prior work~\cite{TRD,OPD-Aha}, this exposes a challenge at the point where generated reasoning becomes an action with environmental consequences: \emph{how can an agent recover an appropriate next action while retaining its erroneous reasoning?}

Existing approaches refine trajectories, backtrack to safer prefixes, let the teacher take over generation, or reconstruct supervision targets~\cite{TRD,MOTAB,Relay-OPD,OPD-Aha}.
We instead teach the agent to reconsider its next action while keeping the preceding reasoning.
The key insight is simple: recognizing that a decision needs another look is useful only if the model also knows what to do next.
We therefore teach the model both when to reconsider and how to follow that decision with an appropriate action.

In this work, we introduce ReActOPSD, a two-stage method that first teaches this behavior and then strengthens it through autonomous interaction.
In the first stage, we keep the student's original reasoning and train what follows it.
When the reasoning is labeled as erroneous, the model learns to generate \texttt{<RETHINK>} immediately followed by a reference action, while for examples not labeled as erroneous, it learns to continue with the original action.
In this way, the marker learns its meaning through the action that follows it: the model is explicitly taught that mistaken reasoning need not be followed by a mistaken action.
Jointly learning the marker and its action continuation gives the model both a way to signal reconsideration and a learned way to act on it, without rewriting the reasoning or adding a separate reflection passage.

The second stage develops this ability on the model's own interaction trajectories, using the marker to connect action reconsideration with more specific teacher guidance.
The policy first completes its interactions independently.
Afterward, an analyzer reviews the trajectory and environment feedback to produce local hints for the decisions at which the policy generated \texttt{<RETHINK>}.
The teacher then evaluates the original responses using task skills, supplemented by these hints at the selected decisions, and its scores are combined with task rewards to update the policy~\cite{SDAR,GRPO}.
The same marker therefore serves two purposes: (i) during interaction, it helps the policy choose an action after reconsideration, (ii) during training, it identifies where the teacher receives additional, decision-specific information.
This links the two stages, i.e., the first teaches how to recover an action after faulty reasoning, and the second further trains that behavior using both hindsight guidance and the actual consequences of the policy's actions.
Importantly, local hints arrive only after interaction and never supply the policy's actions during sampling.
Consequently, at deployment, the model decides when to reconsider and what to do next on its own.

Our contributions can be summarized as follows.
First, we identify reasoning-induced action lock-in in agent self-distillation, showing through action-level scoring diagnostics and paired prefix comparisons how erroneous reasoning can bias both action selection and teacher evaluation.
Second, we propose ReActOPSD, which jointly learns reconsideration decisions and subsequent actions, and uses the same reconsideration marker to select decisions for local teacher guidance during online training.
Third, we demonstrate improved action recovery from fixed erroneous prefixes under forced reconsideration and performance gains across five benchmarks.
On ALFWorld~\cite{alfworld}, Qwen2.5-1.5B and 3B reach success rates of $90.71\%$ and $84.29\%$, exceeding GRPO+OPSD by $20.71$ and $12.14$ percentage points, respectively.
On WebShop~\cite{webshop}, the two models achieve $71.43\%$ and $70.71\%$ success, while their mean exact-match accuracies across seven Search-QA datasets~\cite{searchqa} reach $35.89\%$ and $40.44\%$.
Domain-specific adaptations achieve $83.33\%$ success on EmbodiedBench Navigation~\cite{EmbodiedBench} and improve GenEvolve-Bench~\cite{GenEvolve} KScore from GenEvolve's $46.43\%$ to $49.23\%$.

\section{Related Work}
\label{sec:related}

\subsection{Agentic Post-Training with Verifiable Rewards}
\label{sec:rw_agentic_rl}

Reinforcement learning with verifiable rewards has progressed from single-turn reasoning tasks, such as mathematics and coding~\cite{DeepSeek-R1}, to long-horizon agentic tasks requiring sustained interaction with the environment~\cite{RAGEN}.
However, outcome-based optimization methods such as GRPO~\cite{GRPO} rely on sparse terminal rewards and typically assign a shared trajectory-level advantage to all decisions, limiting their ability to distinguish the contributions of individual actions.
Recent approaches address this limitation by introducing finer-grained credit assignment through intermediate value estimation or comparisons of trajectories revisiting similar environment states~\cite{AgentPRM,GIGPO}.
While these methods improve the attribution of task outcomes to intermediate decisions, they remain primarily driven by reward-based feedback.
In contrast, our work complements outcome-based RL with privileged self-distillation, providing token-level guidance to improve action correction under erroneous reasoning.

\subsection{On-Policy Self-Distillation}
\label{sec:rw_opsd}

On-policy distillation trains a student to match teacher distributions along its own generated trajectories, reducing the distribution mismatch between training and inference~\cite{OPD}.
Building on this paradigm, on-policy self-distillation (OPSD) constructs privileged teachers using reference reasoning, environmental feedback, or task-specific skills to provide token-level supervision~\cite{OPSD,SDPO,Skill-SD}.
Subsequent approaches further improve the use of teacher guidance through advantage reweighting based on teacher--student log-probability differences~\cite{RLSD}, auxiliary distillation objectives~\cite{SDAR}, and localized hindsight feedback~\cite{AHEAD}.
Despite these advances, privileged information does not necessarily translate into effective corrective supervision at action positions.
When conditioned on the student's erroneous reasoning prefix, the teacher may still favor an incorrect action, weakening its ability to guide action recovery.
Our work addresses this limitation by enabling corrective action learning under erroneous reasoning while strengthening teacher guidance at the decisions requiring reconsideration.

\subsection{Prefix Failure and Corrective Learning}
\label{sec:rw_prefix_failure}

Recent studies have identified prefix failure as a limitation of on-policy distillation, where erroneous student-generated prefixes can compromise teacher guidance despite access to privileged information.
Existing approaches mitigate this issue by refining student trajectories~\cite{TRD}, backtracking to reliable prefixes for corrective generation~\cite{MOTAB}, or allowing the teacher to temporarily take over generation~\cite{Relay-OPD}.
Alternatively, OPD-Aha~\cite{OPD-Aha} retains the shared student prefix and reconstructs corrective supervision by contrasting teacher predictions under different visual conditions.
While these methods improve correction through trajectory refinement or supervision reconstruction, they do not explicitly address action recovery when an agent's preceding reasoning is already erroneous.
In contrast, we preserve the original reasoning and learn to reconsider subsequent actions through a dedicated token, while using reconsideration signals to provide targeted teacher guidance during self-distillation.

\section{Preliminary Analysis}
\label{sec:preliminary}

\subsection{Preliminaries}
\label{sec:opsd-preliminaries}

\noindent\textbf{Interaction policy.}
Let $\pi_\theta$ denote a language model policy that interacts with an environment.
At decision step $i$, given a context $h_i$ comprising the task, observations, interaction history, and admissible actions, the policy generates a response $y_i$ consisting of reasoning $r_i$ followed by an action-containing suffix $u_i$:
\begin{equation}
\label{eq:opsd-policy}
\begin{aligned}
y_i &= r_i \Vert u_i,\\
\pi_\theta(y_i\mid h_i)
&= \pi_\theta(r_i\mid h_i)\,
   \pi_\theta(u_i\mid h_i,r_i),
\end{aligned}
\end{equation}
where $\Vert$ denotes sequence concatenation.
The environment executes the action $a_i=\operatorname{Parse}(y_i)$ extracted from the response.
The policy is optimized to maximize the expected return over interaction trajectories $\tau$, i.e., $\mathbb{E}_{\tau\sim\pi_\theta}[R(\tau)]$.

\noindent\textbf{Shared-Prefix Self-Distillation.}
In OPSD, the student and teacher share the same model parameters but differ in their conditioning information.
The student generates trajectories under the original context $h_i$, whereas the teacher evaluates the sampled responses under an augmented context $c_i$ containing privileged training-time information.
For the $j$-th sampled token $y_{ij}$, both models condition on the same generated prefix $y_{i,<j}$.
The resulting token-level log-probability difference is
\begin{equation}
\label{eq:opsd-score-gap}
\begin{aligned}
e_{ij}
={}& \log\pi_\theta(y_{ij}\mid c_i,y_{i,<j})\\
&-\log\pi_\theta(y_{ij}\mid h_i,y_{i,<j}).
\end{aligned}
\end{equation}
This shared-prefix formulation allows privileged information to influence teacher evaluations without altering the student's generated history.

\subsection{Action Lock-in Analysis}
\label{sec:problem-setup}

\begin{figure}[!t]
    \centering
    \includegraphics[trim=0bp 4bp 0bp 2bp,clip,width=0.98\columnwidth]{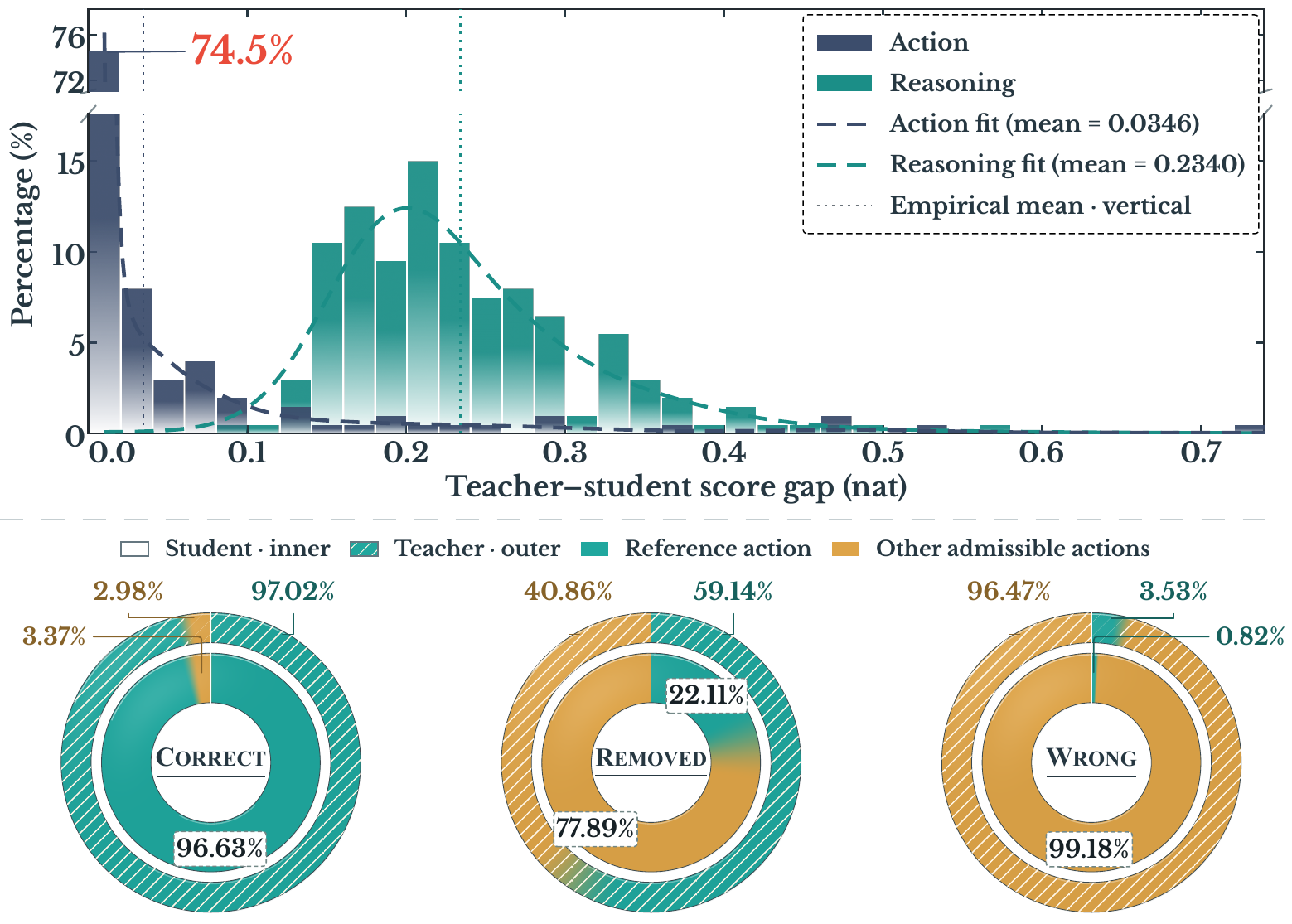}
    \caption{\textbf{Action diagnostics in self-distillation with a shared prefix.}
    \textbf{Top:} Distribution of absolute teacher--student log-probability gaps for sampled reasoning and action tokens, with action positions exhibiting substantially smaller gaps.
    \textbf{Bottom:} Teacher and student probabilities assigned to the reference action under correct, removed, and erroneous reasoning prefixes.
    Outer and inner rings represent teacher and student predictions, respectively.
    Experimental details are provided in the appendix.}
    \label{fig:prefix-diagnostics}
\end{figure}

\begin{figure*}[t]
    \centering
    \includegraphics[trim=0bp 12bp 0bp 3bp,clip,width=0.95\textwidth]{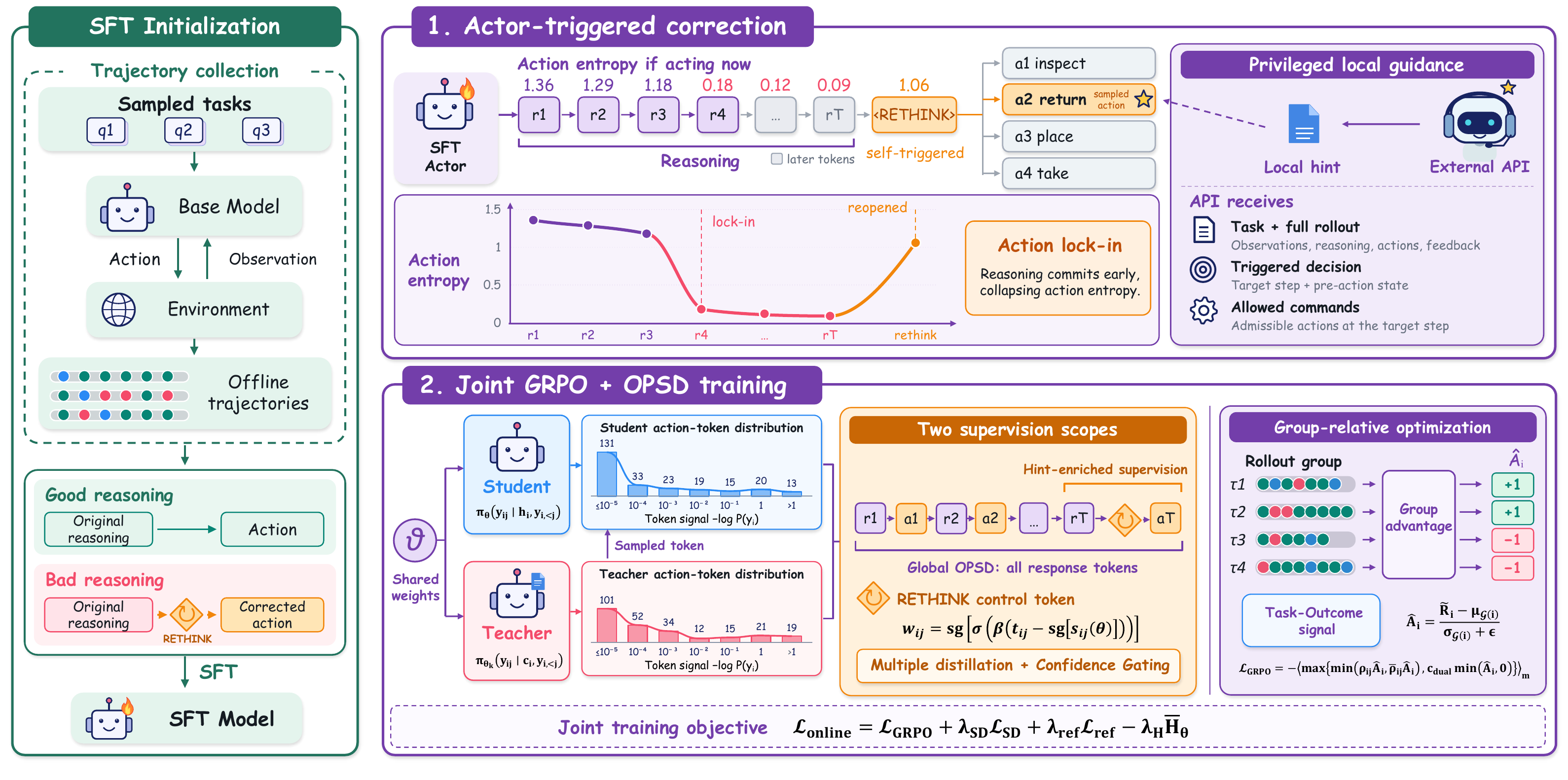}
    \caption{\textbf{Overview of ReActOPSD.}
    Stage 1 jointly learns selective reconsideration and action continuation through supervised fine-tuning.
    Stage 2 uses policy-generated \texttt{<RETHINK>} markers to identify decisions for local teacher guidance, followed by joint optimization with GRPO and OPSD.
    Local hints are provided only to the teacher after interaction and are unavailable to the policy during rollout and inference.}
    \label{fig:ReActOPSD-pipeline}
\end{figure*}

\noindent\textbf{Weak Action Supervision.}
On-policy self-distillation transfers privileged information through teacher--student prediction differences.
In \cref{fig:prefix-diagnostics}, the mean absolute log-probability gap for sampled action tokens is approximately $1/6.8$ of that for reasoning tokens, indicating weaker changes in the teacher's action scores.

\noindent\textbf{Reasoning-Prefix Bias.}
To isolate the effect of preceding reasoning, we compare correct, erroneous, and removed reasoning in a fixed state, keeping the interaction history and candidate actions unchanged.
With correct reasoning, both models assign high probability to the reference action (over $96\%$).
Replacing it with erroneous reasoning reduces this probability to below $4\%$ for both models, with only a small teacher--student difference.
Removing the reasoning restores a substantial teacher advantage, indicating that privileged information can influence action judgments when the erroneous reasoning is absent.
These comparisons show how incorrect reasoning can bias action selection and suppress the teacher's corrective preference despite privileged information.

\noindent\textbf{Limited Action Recovery.}
Under identical histories and fixed erroneous reasoning, GRPO+OPSD improves the correct-action rate over the base model by only $1$ percentage point.
Together, these observations reveal \emph{reasoning-induced action lock-in}: erroneous reasoning not only biases the student's subsequent action but also constrains the teacher's corrective guidance under the shared prefix.
Consequently, privileged information alone may be insufficient to redirect action generation once the preceding reasoning has committed to an incorrect decision.
Appendix~\ref{app:prefix-diagnostics} provides the diagnostic protocols.

\section{Method}
\label{sec:method}

ReActOPSD learns to reconsider actions without revising preceding reasoning (\cref{fig:ReActOPSD-pipeline}).
Supervised initialization jointly teaches when to reconsider and how to continue with an appropriate action.
Online training then uses the learned markers to select local teacher guidance, combining self-distillation with outcome-based reinforcement learning.

\subsection{Learning Selective Reconsideration}
\label{sec:ReActOPSD-init}

We introduce a special token $M=\text{\texttt{<RETHINK>}}$ to denote reconsideration at the reasoning--action boundary.
Rather than revising the generated reasoning $r_i$, we learn whether to emit $M$ and how to generate the subsequent action.

\noindent\textbf{Constructing supervised suffixes.}
We construct initialization examples using decision-level reasoning reliability labels $b_i\in\{0,1\}$.
Given the context $h_i$ and generated reasoning $r_i$, we assign $b_i=1$ when the reasoning contains uncorrected errors that could mislead the next action, and $b_i=0$ otherwise, excluding ambiguous cases.
For $b_i=0$, the target retains the sampled action $a_i^{\mathrm{src}}$; for $b_i=1$, it replaces the action with the legal reference action $a_i^\star$ and prepends $M$.
Let $\operatorname{Act}(a)$ denote an action command enclosed in action tags.
The supervised suffix is defined as
\begin{equation}
\label{eq:opsd-target-suffix}
u_i^\star =
\begin{cases}
\operatorname{Act}(a_i^{\mathrm{src}})\Vert\mathrm{EOS},
    & b_i=0,\\[1mm]
M\Vert\operatorname{Act}(a_i^\star)\Vert\mathrm{EOS},
    & b_i=1.
\end{cases}
\end{equation}

\noindent\textbf{Joint reconsideration and action learning.}
We model the reconsideration decision through the probability of generating $M$ under the full-vocabulary distribution,
$g_\theta(h_i,r_i)=\pi_\theta(M\mid h_i,r_i)$,
without introducing a separate classification head.
We jointly optimize the supervised suffix and reconsideration decision:
\begin{equation}
\label{eq:opsd-init-loss}
\begin{aligned}
\mathcal L_{\mathrm{init}}
={}&\mathbb E_{i\sim\mathcal D_{\mathrm{init}}}
\Big[
-\frac{1}{|u_i^\star|}
\log\pi_\theta(u_i^\star\mid h_i,r_i)\\
&\qquad+\lambda_b\,
\operatorname{BCE}\big(g_\theta(h_i,r_i),b_i\big)
\Big],
\end{aligned}
\end{equation}
where the suffix likelihood is normalized by sequence length and $\lambda_b$ balances the reconsideration supervision.
Joint marker and action learning enables correction after erroneous reasoning, without backtracking or an additional reflection passage.

\subsection{Policy-Triggered Teacher Guidance}
\label{sec:opsd-teacher-guidance}

At training round $k$, $\pi_{\theta_k}$ independently collects trajectories under $h_i$.
After rollout, policy-generated markers select decisions for local teacher guidance; hints are unavailable during action sampling.

\noindent\textbf{Constructing the teacher context.}
Let $z_i=\mathbb I[M\in y_i]$ indicate whether the policy generates the reconsideration marker at decision $i$.
For triggered decisions, an analyzer uses the completed trajectory and environmental feedback to produce a local hint $\ell_i$.
Hints passing format and command-legality checks are combined with static task skills $k_i$ to construct the privileged teacher context:
\begin{equation}
\label{eq:opsd-teacher-context}
c_i =
\begin{cases}
\mathcal C(h_i;k_i,\ell_i),
    & z_i=1\ \text{and}\ \ell_i\text{ passes checks},\\[1mm]
\mathcal C(h_i;k_i,\varnothing),
    & \text{otherwise},
\end{cases}
\end{equation}
where $\mathcal C$ prepends the guidance to $h_i$ subject to the context-length budget.
The marker selects decisions for guidance, and validity checks determine hint inclusion. The student always conditions on $h_i$.

\noindent\textbf{Conditional scoring of sampled responses.}
The teacher evaluates the original sampled response using the augmented context $c_i$ and the pre-update parameters $\theta_k$.
Its token-level log probabilities are cached as fixed targets, while the student is optimized under the original context $h_i$:
\begin{equation}
\label{eq:opsd-teacher-student-scores}
\begin{aligned}
t_{ij}
&=\operatorname{sg}\!\left[
\log\pi_{\theta_k}(y_{ij}\mid c_i,y_{i,<j})
\right],\\
s_{ij}(\theta)
&=\log\pi_\theta(y_{ij}\mid h_i,y_{i,<j}),
\end{aligned}
\end{equation}
where $\operatorname{sg}$ denotes stop-gradient.
Both scores are computed on the same sampled tokens and prefixes, covering reasoning, reconsideration, and action generation.
Local hints modify only the teacher's conditioning information; they neither replace sampled actions nor introduce an additional action-specific objective.

\subsection{Online Self-Distillation and Joint Optimization}
\label{sec:opsd-online-optimization}

We combine token-level self-distillation and outcome-based reinforcement learning on the same on-policy trajectories.

\noindent\textbf{Conditional self-distillation.}
Let $m_{ij}$ indicate valid response tokens and $\langle\cdot\rangle_m$ denote averaging over valid tokens within a microbatch.
We adopt a confidence-gated sampled-token distillation objective:
\begin{equation}
\label{eq:opsd-distillation-loss}
\begin{aligned}
\Delta_{ij}
&=t_{ij}-\operatorname{sg}[s_{ij}(\theta)],\\
w_{ij}
&=\operatorname{sg}\!\left[
\sigma(\beta\Delta_{ij})
\right],\\
\mathcal L_{\mathrm{SD}}
&=\left\langle
w_{ij}[t_{ij}-s_{ij}(\theta)]
\right\rangle_m,
\end{aligned}
\end{equation}
where $\sigma$ denotes the sigmoid function and $\beta$ controls the sensitivity of the confidence gate.
Since both teacher scores and gating weights are detached, the gradient with respect to $\theta$ is equivalent to that of weighted negative log-likelihood on sampled tokens.
Unlike the supervised initialization, which directly trains reference action continuations, online self-distillation reweights sampled-token supervision according to the teacher--student score difference.

\noindent\textbf{Task reward optimization.}
We employ group relative policy optimization (GRPO) to optimize task outcomes while penalizing invalid action formats.
For decision $i$, let $R_{\tau(i)}$ denote the return of its trajectory and $v_i\in\{0,1\}$ indicate whether the generated action satisfies the required format.
The penalized return and normalized group-relative advantage are
\begin{equation}
\label{eq:opsd-advantage}
\begin{aligned}
\widetilde R_i
&=R_{\tau(i)}-\lambda_{\mathrm{fmt}}(1-v_i),\\
\widehat A_i
&=\frac{
\widetilde R_i-\mu_{\mathcal G(i)}
}{
\sigma_{\mathcal G(i)}+\epsilon
},
\end{aligned}
\end{equation}
where $\mathcal G(i)$ denotes the group of decision samples obtained by expanding and aligning trajectories for the same task.
Here, $\mu_{\mathcal G(i)}$ and $\sigma_{\mathcal G(i)}$ are the mean and standard deviation of the penalized returns within the group, and $\epsilon>0$ ensures numerical stability.
All valid tokens within a response share the same advantage $\widehat A_i$ and are optimized using the dual-clip GRPO objective $\mathcal L_{\mathrm{GRPO}}$.

\noindent\textbf{Joint objective.}
We additionally regularize the policy against the fixed initialization of the second stage through $\mathcal L_{\mathrm{ref}}$ and encourage exploration using the mean next-token entropy $\overline H_\theta$.
The overall training objective is
\begin{equation}
\label{eq:opsd-online-loss}
\begin{aligned}
\mathcal L_{\mathrm{online}}
={}&\mathcal L_{\mathrm{GRPO}}
+\lambda_{\mathrm{SD}}\mathcal L_{\mathrm{SD}}
+\lambda_{\mathrm{ref}}\mathcal L_{\mathrm{ref}}
-\lambda_H\overline H_\theta.
\end{aligned}
\end{equation}
All objectives are computed over valid response tokens, jointly optimizing reasoning, reconsideration, and action generation.
At inference, $\pi_\theta$ autonomously generates reasoning, decides whether to reconsider, and produces the next action without privileged guidance.

\begin{table*}[!t]
\centering
\caption{\textbf{Performance comparison across five benchmarks.}
We report success rates (\%) on ALFWorld and EmbodiedBench Navigation, exact-match accuracy (\%) on Search-QA, and task-completion scores and success rates on WebShop.
For GenEvolve-Bench, $F$, $V$, $T$, $A$, and KScore denote instruction fidelity, visual correctness, text accuracy, aesthetic quality, and the composite score, respectively; all five scores are reported as percentages.
The \OPSDCaptionKey{OPSDBestBG}{\textbf{best}} and \OPSDCaptionKey{OPSDSecondBG}{\underline{second-best}} numerical results are highlighted within each panel.}
\label{tab:main_results}
\begingroup
\fontsize{9}{10}\selectfont
\settowidth{\OPSDMethodWidth}{\hspace*{3pt}\textbf{ReActOPSD}~\textsc{(ours)}}
\settowidth{\OPSDNumberWidth}{\textbf{00.00}}
\settowidth{\OPSDWideNumberWidth}{\textbf{100.00}}
\setlength{\tabcolsep}{\dimexpr(\textwidth-\OPSDMethodWidth-15\OPSDNumberWidth-2\OPSDWideNumberWidth)/36\relax}
\renewcommand{\arraystretch}{1}
\setlength{\aboverulesep}{0pt}
\setlength{\belowrulesep}{0pt}
\begin{tabular}{p{\OPSDMethodWidth}*{2}{>{\raggedleft\arraybackslash}p{\OPSDNumberWidth}}*{2}{>{\raggedleft\arraybackslash}p{\OPSDWideNumberWidth}}*{13}{>{\raggedleft\arraybackslash}p{\OPSDNumberWidth}}}
\toprule[0.8pt]
\multirow{2}{*}[-0.234pt]{\textbf{Method}} & \multicolumn{7}{>{\columncolor{OPSDBenchGray}[\dimexpr\tabcolsep-.3pt\relax][\dimexpr\tabcolsep-.3pt\relax]}l}{\OPSDBenchHeader{alf}{ALFWorld}{alfworld}} & \multicolumn{8}{>{\columncolor{OPSDBenchGray}[\dimexpr\tabcolsep-.3pt\relax][\dimexpr\tabcolsep-.3pt\relax]}l}{\OPSDBenchHeader{qa}{Search-QA}{searchqa}} & \multicolumn{2}{>{\columncolor{OPSDBenchGray}[\dimexpr\tabcolsep-.3pt\relax][\dimexpr\tabcolsep-.3pt\relax]}l}{\OPSDBenchHeader{web}{WebShop}{webshop}} \\
\cmidrule(l{.3pt}r{.3pt}){2-8}\cmidrule(l{.3pt}r{.3pt}){9-16}\cmidrule(l{.3pt}r{.3pt}){17-18}
& \multicolumn{1}{c}{\makebox[0pt][c]{Pick}} & \multicolumn{1}{c}{\makebox[0pt][c]{Look}} & \multicolumn{1}{c}{\makebox[0pt][c]{Clean}} & \multicolumn{1}{c}{\makebox[0pt][c]{Heat}} & \multicolumn{1}{c}{\makebox[0pt][c]{Cool}} & \multicolumn{1}{c}{\makebox[0pt][c]{Pick2}} & \multicolumn{1}{c}{\makebox[0pt][c]{\textbf{Avg.}}} & \multicolumn{1}{c}{\makebox[0pt][c]{NQ}} & \multicolumn{1}{c}{\makebox[0pt][c]{Triv}} & \multicolumn{1}{c}{\makebox[0pt][c]{Pop}} & \multicolumn{1}{c}{\makebox[0pt][c]{Hotp}} & \multicolumn{1}{c}{\makebox[0pt][c]{2Wk}} & \multicolumn{1}{c}{\makebox[0pt][c]{MuS}} & \multicolumn{1}{c}{\makebox[0pt][c]{Bam}} & \multicolumn{1}{c}{\makebox[0pt][c]{\textbf{Avg.}}} & \multicolumn{1}{c}{\makebox[0pt][c]{\textbf{Score}}} & \multicolumn{1}{c}{\makebox[0pt][c]{\textbf{SR}\OPSDBenchSeparators}} \\
\midrule[0.45pt]
\rowcolor{OPSDModelGray}
\multicolumn{18}{l}{\strut\textit{Qwen2.5-1.5B-Instruct}} \\
\strut\mbox{\hspace*{3pt}Vanilla~\cite{Qwen2.5}}
  & 14.29 & 7.69 & 3.70 & 6.25 & 4.00 & 8.33 & 7.86
  & 10.72 & 25.65 & \OPSDSecondCell{16.85} & 8.22 & 15.08 & 1.82 & 9.60 & 12.56
  & 31.26 & 20.00 \\
\strut\mbox{\hspace*{3pt}GRPO~\cite{GRPO}}
  & 80.00 & 46.15 & 74.07 & 68.75 & 64.00 & \OPSDSecondCell{66.67} & 69.29
  & \OPSDSecondCell{17.04} & \OPSDSecondCell{35.74} & 14.73 & \OPSDSecondCell{16.68} & \OPSDSecondCell{24.94} & 3.68 & \OPSDSecondCell{12.00} & \OPSDSecondCell{17.83}
  & \OPSDSecondCell{74.73} & \OPSDSecondCell{64.29} \\
\strut\mbox{\hspace*{3pt}HINT-SD~\cite{HINT-SD}}
  & 25.71 & 7.69 & 14.81 & 0.00 & 8.00 & 4.17 & 12.14
  & 9.11 & 28.55 & 12.87 & 9.59 & 13.06 & 2.85 & 11.20 & 12.46
  & 17.05 & 7.86 \\
\strut\mbox{\hspace*{3pt}GRPO+OPSD~\cite{OPSD}}
  & 77.14 & 61.54 & \OPSDSecondCell{81.48} & \OPSDSecondCell{81.25} & 52.00 & 62.50 & 70.00
  & 16.76 & 35.43 & 14.26 & 16.61 & 23.87 & 3.64 & 10.40 & 17.28
  & 69.92 & 57.86 \\
\strut\mbox{\hspace*{3pt}RLSD~\cite{RLSD}}
  & 77.14 & 46.15 & 62.96 & 68.75 & \OPSDSecondCell{72.00} & 50.00 & 65.00
  & 15.04 & 33.26 & 13.86 & 15.40 & 22.43 & 2.98 & 5.60 & 15.51
  & 71.73 & 61.43 \\
\strut\mbox{\hspace*{3pt}SDAR~\cite{SDAR}}
  & \OPSDSecondCell{85.71} & \OPSDSecondCell{69.23} & 70.37 & 68.75 & 64.00 & \OPSDSecondCell{66.67} & \OPSDSecondCell{72.14}
  & 16.01 & 34.14 & 14.28 & 15.94 & 23.57 & \OPSDSecondCell{3.85} & \OPSDSecondCell{12.00} & 17.11
  & 72.77 & 62.86 \\
\strut\mbox{\hspace*{3pt}\textbf{ReActOPSD}~\textsc{(ours)}}
  & \OPSDBestCell{97.14} & \OPSDBestCell{84.62} & \OPSDBestCell{100.00} & \OPSDBestCell{100.00} & \OPSDBestCell{84.00} & \OPSDBestCell{75.00} & \OPSDBestCell{90.71}
  & \OPSDBestCell{43.16} & \OPSDBestCell{59.64} & \OPSDBestCell{41.41} & \OPSDBestCell{37.30} & \OPSDBestCell{31.35} & \OPSDBestCell{12.78} & \OPSDBestCell{25.60} & \OPSDBestCell{35.89}
  & \OPSDBestCell{81.26} & \OPSDBestCell{71.43} \\
\rowcolor{OPSDModelGray}
\multicolumn{18}{l}{\strut\textit{Qwen2.5-3B-Instruct}} \\
\strut\mbox{\hspace*{3pt}Vanilla~\cite{Qwen2.5}}
  & 48.57 & 30.77 & 11.11 & 12.50 & 8.00 & 8.33 & 21.43
  & 24.49 & 48.12 & 29.48 & 26.36 & 25.28 & 7.24 & 21.60 & 26.08
  & 21.61 & 13.57 \\
\strut\mbox{\hspace*{3pt}GRPO~\cite{GRPO}}
  & 88.57 & 46.15 & 51.85 & 50.00 & 64.00 & 54.17 & 62.86
  & 44.57 & \OPSDSecondCell{62.06} & \OPSDBestCell{45.95} & 39.58 & 38.40 & 14.98 & \OPSDSecondCell{32.00} & 39.65
  & 48.69 & 42.86 \\
\strut\mbox{\hspace*{3pt}HINT-SD~\cite{HINT-SD}}
  & 54.29 & 30.77 & 14.81 & 12.50 & 8.00 & 12.50 & 24.29
  & 27.62 & 49.97 & 32.83 & 27.06 & 24.11 & 7.86 & 22.40 & 27.41
  & 9.34 & 3.57 \\
\strut\mbox{\hspace*{3pt}GRPO+OPSD~\cite{OPSD}}
  & 82.86 & \OPSDSecondCell{69.23} & 77.78 & \OPSDSecondCell{81.25} & 64.00 & 54.17 & \OPSDSecondCell{72.14}
  & \OPSDSecondCell{44.93} & 59.90 & 43.02 & 40.04 & 39.09 & 15.97 & \OPSDBestCell{32.80} & 39.39
  & \OPSDSecondCell{77.53} & \OPSDSecondCell{67.86} \\
\strut\mbox{\hspace*{3pt}RLSD~\cite{RLSD}}
  & \OPSDSecondCell{94.29} & \OPSDSecondCell{69.23} & \OPSDSecondCell{81.48} & 37.50 & 60.00 & \OPSDSecondCell{58.33} & 70.71
  & 42.33 & 59.16 & 42.70 & 39.64 & \OPSDBestCell{41.44} & \OPSDBestCell{17.25} & \OPSDSecondCell{32.00} & 39.22
  & 77.49 & 65.00 \\
\strut\mbox{\hspace*{3pt}SDAR~\cite{SDAR}}
  & 85.71 & 61.54 & 74.07 & 56.25 & \OPSDBestCell{72.00} & 45.83 & 68.57
  & 44.68 & 60.25 & \OPSDSecondCell{44.42} & \OPSDSecondCell{40.24} & 39.72 & 15.76 & \OPSDBestCell{32.80} & \OPSDSecondCell{39.70}
  & 69.09 & 60.00 \\
\strut\mbox{\hspace*{3pt}\textbf{ReActOPSD}~\textsc{(ours)}}
  & \OPSDBestCell{97.14} & \OPSDBestCell{76.92} & \OPSDBestCell{100.00} & \OPSDBestCell{87.50} & \OPSDSecondCell{68.00} & \OPSDBestCell{66.67} & \OPSDBestCell{84.29}
  & \OPSDBestCell{46.57} & \OPSDBestCell{62.66} & 43.21 & \OPSDBestCell{42.40} & \OPSDSecondCell{40.20} & \OPSDSecondCell{16.05} & \OPSDSecondCell{32.00} & \OPSDBestCell{40.44}
  & \OPSDBestCell{79.32} & \OPSDBestCell{70.71} \\
\bottomrule[0.8pt]
\end{tabular}
\endgroup

\par\vspace{4pt}
\noindent\begin{minipage}[t]{0.385\textwidth}
\vspace{0pt}
\begingroup
\fontsize{9}{10}\selectfont
\setlength{\tabcolsep}{2pt}
\renewcommand{\arraystretch}{1}
\setlength{\aboverulesep}{0pt}
\setlength{\belowrulesep}{0pt}
\begin{tabular}{>{\raggedright\arraybackslash}p{\dimexpr.50\linewidth-2\tabcolsep\relax}
  *{2}{>{\centering\arraybackslash}p{\dimexpr.25\linewidth-2\tabcolsep\relax}}}
\toprule[0.8pt]
\multicolumn{3}{>{\columncolor{OPSDBenchGray}[\dimexpr\tabcolsep-.3pt\relax][\dimexpr\tabcolsep-.3pt\relax]}l}{\OPSDBenchHeader{nav}{EmbodiedBench Navigation}{EmbodiedBench}}\\
\cmidrule(l{.3pt}r{.3pt}){1-3}
\textbf{Method} & Successes & \textbf{SR (\%)}\\
\midrule[0.45pt]
\rowcolor{OPSDModelGray}
\multicolumn{3}{l}{\strut\textit{Qwen2.5-VL-3B}}\\
\strut VP+GRPO~\cite{GRPO} & 17 & 28.33\\
\strut VP+GiGPO~\cite{GIGPO} & 18 & 30.00\\
\strut VP+SRGPO~\cite{SeeNavAgent} & \OPSDSecondCell{48} & \OPSDSecondCell{80.00}\\
\strut VP+SRGPO+OPSD~\cite{OPSD} & 46 & 76.67\\
\strut\textbf{ReActOPSD}~\textsc{(ours)} & \OPSDBestCell{50} & \OPSDBestCell{83.33}\\
\bottomrule[0.8pt]
\end{tabular}
\endgroup
\end{minipage}\hfill
\begin{minipage}[t]{0.600\textwidth}
\vspace{0pt}
\begingroup
\fontsize{9}{10}\selectfont
\setlength{\tabcolsep}{2pt}
\renewcommand{\arraystretch}{1}
\setlength{\aboverulesep}{0pt}
\setlength{\belowrulesep}{0pt}
\begin{tabular}{>{\raggedright\arraybackslash}p{\dimexpr.32\linewidth-2\tabcolsep\relax}
  *{4}{>{\centering\arraybackslash}p{\dimexpr.135\linewidth-2\tabcolsep\relax}}
  >{\centering\arraybackslash}p{\dimexpr.14\linewidth-2\tabcolsep\relax}}
\toprule[0.8pt]
\multicolumn{6}{>{\columncolor{OPSDBenchGray}[\dimexpr\tabcolsep-.3pt\relax][\dimexpr\tabcolsep-.3pt\relax]}l}{\OPSDBenchHeader{img}{GenEvolve-Bench}{GenEvolve}}\\
\cmidrule(l{.3pt}r{.3pt}){1-6}
\textbf{Method} & $F$ & $V$ & $T$ & $A$ & \textbf{KScore}\\
\midrule[0.45pt]
\rowcolor[HTML]{F5F2EC}
\multicolumn{6}{l}{\strut\textit{Agent policy: Qwen3-VL-2B-Instruct}}\\
\noalign{\vskip-0.45pt}
\midrule[0.45pt]
\rowcolor{OPSDModelGray}
\multicolumn{6}{l}{\strut\textit{Agent image generator: Qwen-Image-Edit-2511}}\\
\strut Qwen-Image~\cite{qwenimage} & 58.08 & 25.84 & 39.65 & \OPSDSecondCell{76.99} & 39.70\\
\strut GRPO~\cite{GRPO} & 61.28 & 32.91 & 46.80 & 75.47 & 45.56\\
\strut GenEvolve~\cite{GenEvolve} & \OPSDSecondCell{62.54} & \OPSDSecondCell{34.60} & \OPSDSecondCell{47.22} & 74.49 & \OPSDSecondCell{46.43}\\
\strut\textbf{ReActOPSD}~\textsc{(ours)} & \OPSDBestCell{67.26} & \OPSDBestCell{37.29} & \OPSDBestCell{48.74} & \OPSDBestCell{80.98} & \OPSDBestCell{49.23}\\
\bottomrule[0.8pt]
\end{tabular}
\endgroup
\end{minipage}
\end{table*}

\section{Experiments}
\label{sec:experiments}

\subsection{Experimental Setup}
\label{sec:setup}

\noindent\textbf{Benchmarks.}
We evaluate ReActOPSD across five benchmarks covering text-based interaction, visual navigation, and image generation.
ALFWorld~\cite{alfworld} involves household tasks across six categories: Pick, Look, Clean, Heat, Cool, and Pick2.
WebShop~\cite{webshop} requires agents to purchase products satisfying natural-language instructions through an interactive shopping environment.
Search-QA follows Search-R1~\cite{searchqa} and covers seven search-augmented question-answering datasets: Natural Questions~\cite{naturalquestions}, TriviaQA~\cite{TriviaQA}, PopQA~\cite{PopQA}, HotpotQA~\cite{HotpotQA}, 2WikiMultiHopQA~\cite{2WikiMultiHopQA}, MuSiQue~\cite{MuSiQue}, and Bamboogle~\cite{Bamboogle}.
Beyond text-based interaction, EmbodiedBench Navigation~\cite{EmbodiedBench} requires visually grounded navigation to target objects, while GenEvolve-Bench~\cite{GenEvolve} evaluates knowledge-intensive image generation through tool use and drawing-program construction.

\noindent\textbf{Baselines.}
On text benchmarks, we compare three groups: \emph{(i) Vanilla}, the backbone without task-specific post-training; \emph{(ii) single-objective methods}, GRPO~\cite{GRPO} and HINT-SD~\cite{HINT-SD}, which distills hindsight from failed trajectories; and \emph{(iii) hybrid RL--distillation methods}, GRPO+OPSD~\cite{OPSD}, RLSD~\cite{RLSD}, and SDAR~\cite{SDAR}, integrating distillation through auxiliary objectives, advantage reweighting, and token-level gating, respectively.
For navigation, we follow the visual prompting scheme of SeeNav-Agent~\cite{SeeNavAgent} and compare with VP+GRPO, VP+GiGPO, VP+SRGPO, and VP+SRGPO+OPSD. For image generation, we compare with direct generation using Qwen-Image and two agent baselines, GRPO and GenEvolve.

\noindent\textbf{Evaluation metrics.}
On ALFWorld, we report per-category and overall success rates; on WebShop, we report the mean purchase reward scaled by 100 and the full-reward success rate.
For Search-QA, we report normalized exact match and its macro-average across seven datasets.
For navigation, we report success rates over 60 tasks; for image generation, we report four quality scores and the composite KScore as percentages over 594 tasks, using a common Qwen3.7-Flash judge.

\noindent\textbf{Implementation details.}
For text-based tasks, we adopt Qwen2.5-1.5B-Instruct and Qwen2.5-3B-Instruct~\cite{Qwen2.5} as backbones, with a supervised initialization learning rate of $2\times10^{-6}$ and 150 online policy updates following SDAR~\cite{SDAR}.
For navigation, we adapt the two-stage design to Qwen2.5-VL-3B~\cite{Qwen2.5-VL} with SRGPO and online self-distillation, evaluating after 120 online updates.
For image generation, we introduce reconsideration learning and local teacher guidance into GenEvolve's native GRPO+SDL framework, using Qwen3-VL-2B-Instruct as the policy and Qwen-Image-Edit-2511 as the generator, with 40 online updates.
Training configurations and visual adaptations are detailed in Appendices~\ref{app:setup-details} and~\ref{app:generalization}.

\begin{figure*}[!t]
    \centering
    \includegraphics[width=0.95\linewidth]{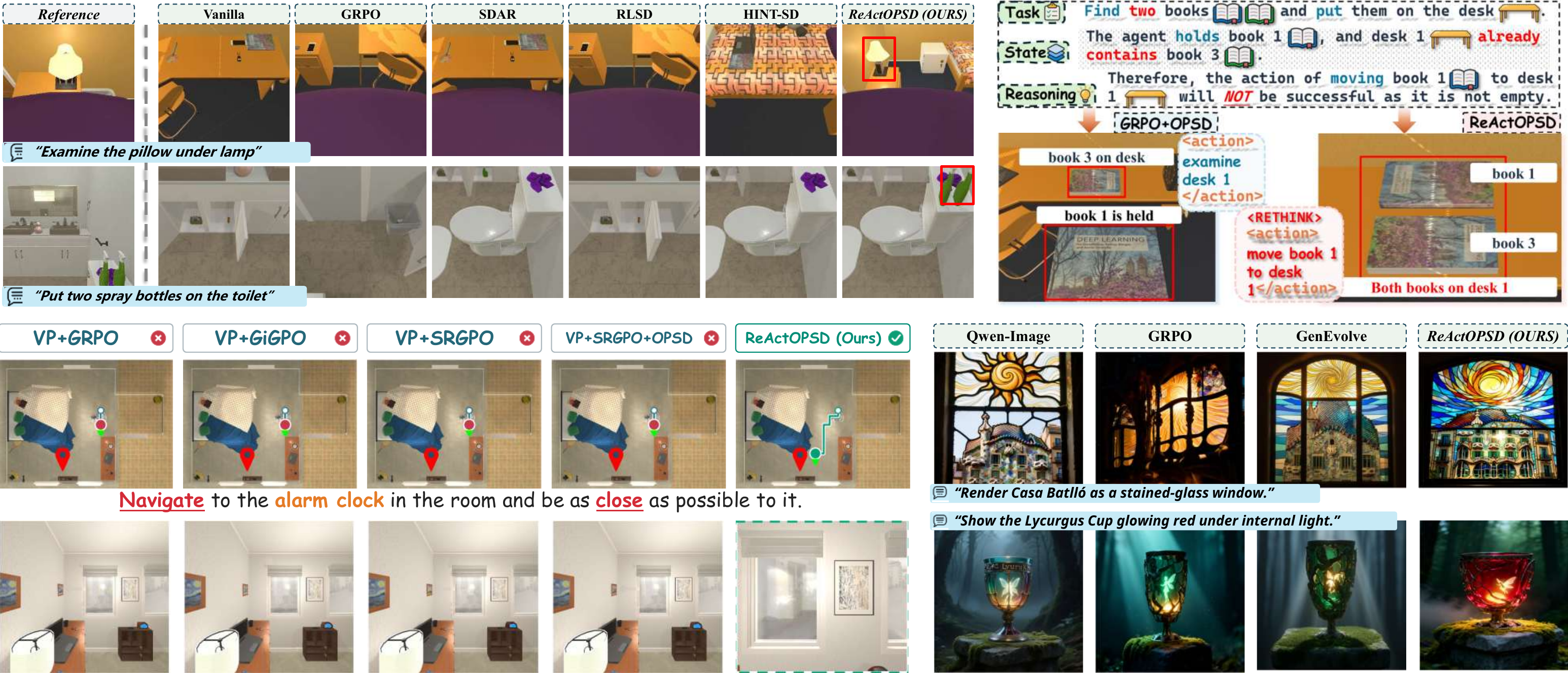}
    \caption{\textbf{Qualitative comparisons across interaction domains.}
    Top left: ALFWorld execution states obtained by replaying text trajectories in AI2-THOR.
    Top right: action recovery under erroneous reasoning in the two-book placement task; the baseline branch illustrates possible repeated examination.
    Bottom left: top-down trajectories and final views for alarm-clock navigation.
    Bottom right: generated images from GenEvolve-Bench under the same original requests; abbreviated instructions are displayed.}
    \label{fig:qualitative_rollouts}
\end{figure*}

\subsection{Main Results}
\label{sec:main_results}

\paragraph{Quantitative results.}
\Cref{tab:main_results} compares ReActOPSD with baselines across the five benchmarks.
On ALFWorld, ReActOPSD improves over GRPO+OPSD by 20.71 and 12.14 percentage points for the 1.5B and 3B models, respectively, reaching success rates of 90.71\% and 84.29\%.
The improvements extend beyond embodied household tasks: on WebShop, both models achieve the highest task-completion scores and success rates, and on Search-QA, ReActOPSD raises the average exact-match accuracy over GRPO+OPSD from 17.28\% to 35.89\% at 1.5B and from 39.39\% to 40.44\% at 3B.
Gains over GRPO+OPSD are larger at 1.5B across all three text benchmarks.

With domain-specific adaptation, ReActOPSD reaches 83.33\% success on visual navigation, exceeding VP+SRGPO and VP+SRGPO+OPSD by 3.33 and 6.67 percentage points, respectively.
On GenEvolve-Bench, KScore increases from 46.43\% (GenEvolve) to 49.23\%.
These experiments support the applicability of the training design beyond text-based interaction.

\paragraph{Qualitative results.}
\Cref{fig:qualitative_rollouts} illustrates task outcomes across three domains. In ALFWorld, the agent incorrectly reasons that an occupied desk cannot hold a second book. Rather than examining the desk again, ReActOPSD emits \texttt{<RETHINK>} and places the held book directly, completing the task without rewriting its reasoning. In navigation, ReActOPSD succeeds at the alarm-clock task, whereas all four baselines fall short. Image-generation examples illustrate visual instruction following in Casa Batll\'{o} and the red transmitted-light effect of the Lycurgus Cup. Additional comparisons appear in Appendix~\ref{app:qualitative}.

\subsection{Training Dynamics}
\label{sec:training_dynamics}

\noindent\textbf{Learning selective reconsideration.}
During supervised initialization, the probability of generating \texttt{<RETHINK>} increasingly separates between reasoning labeled as erroneous and reasoning not labeled as erroneous.
To examine what the marker learns beyond triggering, we measure the change in reference-action log-odds when it is inserted at a fixed reasoning--action boundary.
While both groups exhibit little change initially, marker insertion increasingly favors the corrective action for erroneous reasoning and shifts preference away from the original action for the other group.
The two trends indicate that the model learns both when to reconsider and how to redirect the subsequent action, rather than simply learning to emit a marker.
Appendix~\ref{app:rethink-diagnostics} details these measurements.

\begin{figure}[!t]
    \centering
    \includegraphics[trim=0bp 6bp 0bp 35bp,clip,width=\columnwidth]{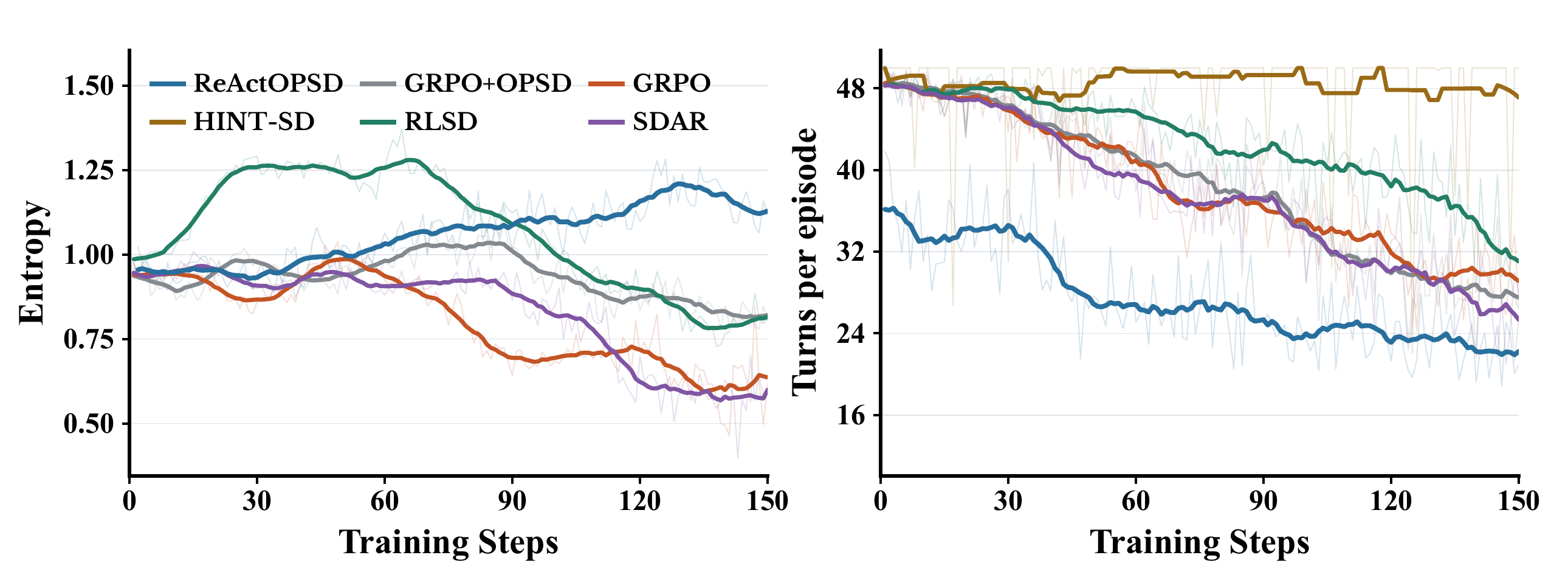}

    \caption{\textbf{Training dynamics on ALFWorld.}
    Left: Response entropy of Qwen2.5-3B-Instruct.
    Right: Average interaction turns of Qwen2.5-1.5B-Instruct
    across sampled trajectories, including failures.
    Translucent curves show raw measurements, while solid
    curves show the smoothed trends.}

    \label{fig:training_dynamics}
\end{figure}

\noindent\textbf{Generation diversity and interaction efficiency.}
\Cref{fig:training_dynamics} compares response entropy for the 3B model and average interaction turns for the 1.5B model on ALFWorld.
Unlike the general decline in baseline entropy, ReActOPSD maintains relatively high entropy with an overall increasing trend.
Meanwhile, its average interaction length decreases to approximately 20 turns, compared with more than 25 for the baselines.
Together with the task-level success rates, these trends suggest that ReActOPSD learns more efficient interaction strategies while retaining diversity in response generation.

\subsection{Diagnostic Analysis}
\label{sec:diagnostic_analysis}

We examine action recovery under fixed erroneous reasoning and isolate the marker's effect, extending \cref{sec:preliminary}.

\noindent\textbf{Action correctness under erroneous reasoning.}
We compare three 3B models on 100 reviewed ALFWorld decisions, holding the interaction history and erroneous reasoning fixed and greedily continuing from the fixed prefix without external hints.
Vanilla and GRPO+OPSD achieve action correctness of 26\% and 27\%, respectively, whereas ReActOPSD reaches 53\%.
This 26-point gain over GRPO+OPSD demonstrates improved action recovery under the same erroneous reasoning.
Complementing this controlled evaluation, the unpaired comparison in \cref{fig:teaser} shows larger action-level teacher--student score gaps for reconsideration decisions receiving local hints.

\noindent\textbf{Reconsideration interventions.}
To isolate the marker's effect, we compare prohibited, autonomous, and forced triggering on 13 erroneous-reasoning states using the same 3B ReActOPSD checkpoint, with histories and reasoning prefixes held fixed.
The confirmed appropriate-action rate increases from 8.17\% with prohibited triggering to 30.77\% with autonomous triggering.
Simply inserting \texttt{<RETHINK>} raises it further to 78.85\%, without rewriting the reasoning or providing external hints.
The 70.67-point gain over prohibited triggering demonstrates the marker's effect on action generation, while the gap to forced triggering highlights room to improve autonomous triggering.
Appendix~\ref{app:rethink-generation-protocol} details sampling and adjudication.

\subsection{Ablation Studies}
\label{sec:ablation}

We assess the contributions of the two training stages on ALFWorld using Qwen2.5-3B-Instruct.
\textbf{w/o Ref Act} removes reference-action supervision for erroneous reasoning during initialization while retaining marker supervision.
\textbf{w/o SFT} skips supervised initialization and uses external API-based step selection and local hints during online training.
\textbf{w/o Loc Hint} retains supervised initialization and static teacher guidance but removes decision-specific local hints.

As shown in \cref{tab:alfworld-unseen}(a), removing reference-action supervision reduces the overall success rate by 3.58 percentage points, indicating the benefit of linking the marker to an appropriate action continuation.
Removing local hints costs 2.86 percentage points, supporting the value of decision-specific teacher guidance beyond supervised initialization.
Replacing supervised initialization and policy-triggered routing with external API-based guidance yields the largest drop of 10.72 percentage points.
These results highlight the complementary roles of learning action reconsideration and providing targeted online supervision.

\begin{table}[t]
\centering
\begingroup
\definecolor{OPSDMixBestBG}{HTML}{FBE6E0}
\definecolor{OPSDMixSecondBG}{HTML}{FDF3F0}
\caption[Ablation and generalization results.]{\textbf{Ablation and generalization on ALFWorld.}
All experiments use Qwen2.5-3B-Instruct. (a) Component ablations on seen140, with changes relative to the full method. (b) Unseen-instance evaluation on unseen134, with gains over GRPO+OPSD. Scores are success rates (\%); changes are in percentage points.
The \OPSDCaptionKey{OPSDMixBestBG}{\textbf{best}} and \OPSDCaptionKey{OPSDMixSecondBG}{\underline{second-best}} results are highlighted.}
\label{tab:alfworld-unseen}
\definecolor{OPSDMixSection}{HTML}{F6F7F8}
\definecolor{OPSDMixRise}{HTML}{C1564B}
\definecolor{OPSDMixFall}{HTML}{347F91}
\definecolor{OPSDMixTie}{HTML}{80858A}
\newcommand{\OPSDMixUp}[1]{\textcolor{OPSDMixRise}{\textuparrow\kern.15pt#1}}
\newcommand{\OPSDMixDown}[1]{\textcolor{OPSDMixFall}{\textdownarrow\kern.15pt#1}}
\newcommand{\OPSDMixEqual}[1]{\textcolor{OPSDMixTie}{=\kern.15pt#1}}
\newsavebox{\OPSDMixScoreBox}
\newlength{\OPSDMixDeltaShift}
\newlength{\OPSDMixDeltaDrop}
\setlength{\OPSDMixDeltaShift}{1.5pt}
\setlength{\OPSDMixDeltaDrop}{6pt}
\newcommand{\OPSDMixValue}[2]{%
  \sbox{\OPSDMixScoreBox}{#1}%
  \mbox{\rule[-7.8pt]{0pt}{16pt}\usebox{\OPSDMixScoreBox}%
    \if\relax\detokenize{#2}\relax\else
      \rlap{\kern\dimexpr\OPSDMixDeltaShift-\wd\OPSDMixScoreBox/2\relax
        \raisebox{-\OPSDMixDeltaDrop}[0pt][7.8pt]{%
          \fontsize{6}{6.5}\selectfont\makebox[0pt][c]{#2}}}%
    \fi\kern2.25pt}%
}
\newcommand{\OPSDMixPlainValue}[1]{%
  \mbox{\rule[-3.6pt]{0pt}{11.8pt}#1\kern2.25pt}%
}
\newcommand{\OPSDMixSectionName}[1]{%
  \textbf{\textsc{\ifXeTeX\addfontfeatures{LetterSpace=.8}\fi#1}}}
\newlength{\OPSDMixMethodWidth}
\newlength{\OPSDMixNumberWidth}
\newlength{\OPSDMixWideWidth}

\fontsize{9}{10.5}\selectfont
\renewcommand{\arraystretch}{1.12}
\setlength{\aboverulesep}{0pt}
\setlength{\belowrulesep}{0pt}
\arrayrulecolor{black!75}
\settowidth{\OPSDMixMethodWidth}{\mbox{\hspace*{1.2pt}No Local Hint}}
\settowidth{\OPSDMixNumberWidth}{\OPSDMixValue{\textbf{00.00}}{}}
\settowidth{\OPSDMixWideWidth}{\OPSDMixValue{\textbf{100.00}}{}}
\setlength{\tabcolsep}{\dimexpr(\linewidth-\OPSDMixMethodWidth-6\OPSDMixNumberWidth-\OPSDMixWideWidth)/16\relax}
\begin{tabular}{p{\OPSDMixMethodWidth}*{2}{>{\raggedleft\arraybackslash}p{\OPSDMixNumberWidth}}>{\raggedleft\arraybackslash}p{\OPSDMixWideWidth}*{4}{>{\raggedleft\arraybackslash}p{\OPSDMixNumberWidth}}}
\toprule[.5pt]
\textbf{Method} & \multicolumn{1}{c}{\makebox[0pt][c]{Pick}}
& \multicolumn{1}{c}{\makebox[0pt][c]{Look}}
& \multicolumn{1}{c}{\makebox[0pt][c]{Clean}}
& \multicolumn{1}{c}{\makebox[0pt][c]{Heat}}
& \multicolumn{1}{c}{\makebox[0pt][c]{Cool}}
& \multicolumn{1}{c}{\makebox[0pt][c]{Pick2}}
& \multicolumn{1}{c}{\makebox[0pt][c]{\textbf{Avg.}}} \\
\midrule[.25pt]

\multicolumn{8}{>{\columncolor{OPSDMixSection}}l}{\makebox[\dimexpr\linewidth-2\tabcolsep\relax][l]{\strut {\fontsize{8.5}{10}\selectfont\textbf{(a)} \OPSDMixSectionName{Ablation}}\hfill{\fontsize{8}{10}\selectfont\color{black!58}seen140}}} \\
\strut\mbox{\hspace*{1.2pt}w/o Ref Act} & \cellcolor{OPSDMixSecondBG}\OPSDMixValue{\underline{94.29}}{\OPSDMixDown{2.85}} & \OPSDMixValue{53.85}{\OPSDMixDown{23.07}} & \cellcolor{OPSDMixSecondBG}\OPSDMixValue{\underline{96.30}}{\OPSDMixDown{3.70}} & \cellcolor{OPSDMixSecondBG}\OPSDMixValue{\underline{81.25}}{\OPSDMixDown{6.25}} & \cellcolor{OPSDMixBestBG}\OPSDMixValue{\textbf{80.00}}{\OPSDMixUp{12.00}} & \cellcolor{OPSDMixSecondBG}\OPSDMixValue{\underline{58.33}}{\OPSDMixDown{8.34}} & \OPSDMixValue{80.71}{\OPSDMixDown{3.58}} \\
\strut\mbox{\hspace*{1.2pt}w/o SFT} & \OPSDMixValue{88.57}{\OPSDMixDown{8.57}} & \OPSDMixValue{61.54}{\OPSDMixDown{15.38}} & \OPSDMixValue{81.48}{\OPSDMixDown{18.52}} & \OPSDMixValue{68.75}{\OPSDMixDown{18.75}} & \OPSDMixValue{72.00}{\OPSDMixUp{4.00}} & \OPSDMixValue{54.17}{\OPSDMixDown{12.50}} & \OPSDMixValue{73.57}{\OPSDMixDown{10.72}} \\
\strut\mbox{\hspace*{1.2pt}w/o Loc Hint} & \cellcolor{OPSDMixSecondBG}\OPSDMixValue{\underline{94.29}}{\OPSDMixDown{2.85}} & \cellcolor{OPSDMixSecondBG}\OPSDMixValue{\underline{69.23}}{\OPSDMixDown{7.69}} & \OPSDMixValue{85.19}{\OPSDMixDown{14.81}} & \cellcolor{OPSDMixBestBG}\OPSDMixValue{\textbf{87.50}}{\OPSDMixEqual{0.00}} & \cellcolor{OPSDMixSecondBG}\OPSDMixValue{\underline{76.00}}{\OPSDMixUp{8.00}} & \cellcolor{OPSDMixBestBG}\OPSDMixValue{\textbf{66.67}}{\OPSDMixEqual{0.00}} & \cellcolor{OPSDMixSecondBG}\OPSDMixValue{\underline{81.43}}{\OPSDMixDown{2.86}} \\
\strut\mbox{\hspace*{1.2pt}\textbf{Full}} & \cellcolor{OPSDMixBestBG}\OPSDMixValue{\textbf{97.14}}{} & \cellcolor{OPSDMixBestBG}\OPSDMixValue{\textbf{76.92}}{} & \cellcolor{OPSDMixBestBG}\OPSDMixValue{\textbf{100.00}}{} & \cellcolor{OPSDMixBestBG}\OPSDMixValue{\textbf{87.50}}{} & \OPSDMixValue{68.00}{} & \cellcolor{OPSDMixBestBG}\OPSDMixValue{\textbf{66.67}}{} & \cellcolor{OPSDMixBestBG}\OPSDMixValue{\textbf{84.29}}{} \\
\midrule[.25pt]
\multicolumn{8}{>{\columncolor{OPSDMixSection}}l}{\makebox[\dimexpr\linewidth-2\tabcolsep\relax][l]{\strut {\fontsize{8.5}{10}\selectfont\textbf{(b)} \OPSDMixSectionName{ALFWorld Generalization}}\hfill{\fontsize{8}{10}\selectfont\color{black!58}unseen134}}} \\
\strut\mbox{\hspace*{1.2pt}GRPO+OPSD} & \cellcolor{OPSDMixSecondBG}\OPSDMixPlainValue{\underline{70.83}} & \cellcolor{OPSDMixSecondBG}\OPSDMixPlainValue{\underline{66.67}} & \cellcolor{OPSDMixSecondBG}\OPSDMixPlainValue{\underline{74.19}} & \cellcolor{OPSDMixSecondBG}\OPSDMixPlainValue{\underline{73.91}} & \cellcolor{OPSDMixSecondBG}\OPSDMixPlainValue{\underline{71.43}} & \cellcolor{OPSDMixSecondBG}\OPSDMixPlainValue{\underline{64.71}} & \cellcolor{OPSDMixSecondBG}\OPSDMixPlainValue{\underline{70.90}} \\
\strut\mbox{\hspace*{1.2pt}\textbf{ReActOPSD}} & \cellcolor{OPSDMixBestBG}\OPSDMixValue{\textbf{75.00}}{\OPSDMixUp{4.17}} & \cellcolor{OPSDMixBestBG}\OPSDMixValue{\textbf{88.89}}{\OPSDMixUp{22.22}} & \cellcolor{OPSDMixBestBG}\OPSDMixValue{\textbf{80.65}}{\OPSDMixUp{6.45}} & \cellcolor{OPSDMixBestBG}\OPSDMixValue{\textbf{91.30}}{\OPSDMixUp{17.39}} & \cellcolor{OPSDMixBestBG}\OPSDMixValue{\textbf{90.48}}{\OPSDMixUp{19.05}} & \cellcolor{OPSDMixBestBG}\OPSDMixValue{\textbf{76.47}}{\OPSDMixUp{11.76}} & \cellcolor{OPSDMixBestBG}\OPSDMixValue{\textbf{83.58}}{\OPSDMixUp{12.69}} \\
\bottomrule[.5pt]
\end{tabular}
\arrayrulecolor{black}
\endgroup
\end{table}

\subsection{Generalization to Unseen Instances}
\label{sec:generalization}

To assess generalization to new task instances, we evaluate the 3B ReActOPSD and GRPO+OPSD checkpoints on 134 unseen ALFWorld tasks without further training.
As shown in \cref{tab:alfworld-unseen}(b), ReActOPSD completes 112 tasks compared with 95 for GRPO+OPSD, improving the overall success rate from 70.90\% to 83.58\%.
The gains extend across all six household task categories, with particularly large improvements on Look, Heat, and Cool.
These gains support generalization to unseen task instances.

\FloatBarrier

\section{Conclusion}
\label{sec:conclusion}

We identify \emph{reasoning-induced action lock-in} in agent self-distillation, where erroneous reasoning biases both student action selection and teacher guidance. To address this limitation, we introduce ReActOPSD, which jointly learns selective reconsideration and corrective action generation while preserving preceding reasoning, and leverages policy-generated reconsideration markers for targeted teacher guidance.
Extensive experiments demonstrate improved action recovery under fixed erroneous reasoning prefixes, while evaluations across ALFWorld, WebShop, and Search-QA show consistent performance gains.
Results on unseen ALFWorld instances support generalization, while task-specific adaptations to visual navigation and knowledge-intensive image generation demonstrate broader applicability.
Together, these findings highlight the importance of restoring action-level corrective supervision when preceding reasoning is unreliable.

\noindent\textbf{Limitations.}
The gap between autonomous and forced triggering suggests that some erroneous decisions remain undetected. Training also relies on reference actions and privileged teacher guidance, which may be costly or difficult to obtain in less structured environments. Future work could improve triggering and reduce dependence on privileged supervision.

\clearpage

\section*{Acknowledgments}
\noindent\textbf{AI assistance.}
We used ChatGPT to assist with language polishing, refining related work and citations, code editing, and figure refinement. All research ideas, methods, and experimental results are the authors’ original work. The authors have reviewed the manuscript and take full responsibility for its content and conclusions.

{
  \small
  \bibliographystyle{ieeenat_fullname}
  \bibliography{main}

@misc{alfworld,
      title={{ALFWorld}: Aligning Text and Embodied Environments for Interactive Learning},
      author={Mohit Shridhar and Xingdi Yuan and Marc-Alexandre Côté and Yonatan Bisk and Adam Trischler and Matthew Hausknecht},
      year={2021},
      eprint={2010.03768},
      archivePrefix={arXiv},
      primaryClass={cs.CL},
      url={https://arxiv.org/abs/2010.03768},
}

@misc{webshop,
      title={{WebShop}: Towards Scalable Real-World Web Interaction with Grounded Language Agents},
      author={Shunyu Yao and Howard Chen and John Yang and Karthik Narasimhan},
      year={2023},
      eprint={2207.01206},
      archivePrefix={arXiv},
      primaryClass={cs.CL},
      url={https://arxiv.org/abs/2207.01206},
}

@misc{searchqa,
      title={{Search-R1}: Training {LLMs} to Reason and Leverage Search Engines with Reinforcement Learning},
      author={Bowen Jin and Hansi Zeng and Zhenrui Yue and Jinsung Yoon and Sercan Arik and Dong Wang and Hamed Zamani and Jiawei Han},
      year={2025},
      eprint={2503.09516},
      archivePrefix={arXiv},
      primaryClass={cs.CL},
      url={https://arxiv.org/abs/2503.09516},
}

@article{naturalquestions,
    title = "{Natural Questions}: A Benchmark for Question Answering Research",
    author = "Kwiatkowski, Tom  and
      Palomaki, Jennimaria  and
      Redfield, Olivia  and
      Collins, Michael  and
      Parikh, Ankur  and
      Alberti, Chris  and
      Epstein, Danielle  and
      Polosukhin, Illia  and
      Devlin, Jacob  and
      Lee, Kenton  and
      Toutanova, Kristina  and
      Jones, Llion  and
      Kelcey, Matthew  and
      Chang, Ming-Wei  and
      Dai, Andrew M.  and
      Uszkoreit, Jakob  and
      Le, Quoc  and
      Petrov, Slav",
    editor = "Lee, Lillian  and
      Johnson, Mark  and
      Roark, Brian  and
      Nenkova, Ani",
    journal = "Transactions of the Association for Computational Linguistics",
    volume = "7",
    year = "2019",
    address = "Cambridge, MA",
    publisher = "MIT Press",
    url = "https://aclanthology.org/Q19-1026/",
    doi = "10.1162/tacl_a_00276",
    pages = "452--466"
}

@misc{TriviaQA,
      title={{TriviaQA}: A Large Scale Distantly Supervised Challenge Dataset for Reading Comprehension},
      author={Mandar Joshi and Eunsol Choi and Daniel S. Weld and Luke Zettlemoyer},
      year={2017},
      eprint={1705.03551},
      archivePrefix={arXiv},
      primaryClass={cs.CL},
      url={https://arxiv.org/abs/1705.03551},
}

@misc{PopQA,
      title={When Not to Trust Language Models: Investigating Effectiveness of Parametric and Non-Parametric Memories},
      author={Alex Mallen and Akari Asai and Victor Zhong and Rajarshi Das and Daniel Khashabi and Hannaneh Hajishirzi},
      year={2023},
      eprint={2212.10511},
      archivePrefix={arXiv},
      primaryClass={cs.CL},
      url={https://arxiv.org/abs/2212.10511},
}

@misc{HotpotQA,
      title={{HotpotQA}: A Dataset for Diverse, Explainable Multi-hop Question Answering},
      author={Zhilin Yang and Peng Qi and Saizheng Zhang and Yoshua Bengio and William W. Cohen and Ruslan Salakhutdinov and Christopher D. Manning},
      year={2018},
      eprint={1809.09600},
      archivePrefix={arXiv},
      primaryClass={cs.CL},
      url={https://arxiv.org/abs/1809.09600},
}

@misc{2WikiMultiHopQA,
      title={Constructing A Multi-hop {QA} Dataset for Comprehensive Evaluation of Reasoning Steps},
      author={Xanh Ho and Anh-Khoa Duong Nguyen and Saku Sugawara and Akiko Aizawa},
      year={2020},
      eprint={2011.01060},
      archivePrefix={arXiv},
      primaryClass={cs.CL},
      url={https://arxiv.org/abs/2011.01060},
}

@misc{MuSiQue,
      title={{MuSiQue}: Multihop Questions via Single-hop Question Composition},
      author={Harsh Trivedi and Niranjan Balasubramanian and Tushar Khot and Ashish Sabharwal},
      year={2022},
      eprint={2108.00573},
      archivePrefix={arXiv},
      primaryClass={cs.CL},
      url={https://arxiv.org/abs/2108.00573},
}

@misc{Bamboogle,
      title={Measuring and Narrowing the Compositionality Gap in Language Models},
      author={Ofir Press and Muru Zhang and Sewon Min and Ludwig Schmidt and Noah A. Smith and Mike Lewis},
      year={2023},
      eprint={2210.03350},
      archivePrefix={arXiv},
      primaryClass={cs.CL},
      url={https://arxiv.org/abs/2210.03350},
}

@misc{GRPO,
      title={{DeepSeekMath}: Pushing the Limits of Mathematical Reasoning in Open Language Models},
      author={Zhihong Shao and Peiyi Wang and Qihao Zhu and Runxin Xu and Junxiao Song and Xiao Bi and Haowei Zhang and Mingchuan Zhang and Y. K. Li and Y. Wu and Daya Guo},
      year={2024},
      eprint={2402.03300},
      archivePrefix={arXiv},
      primaryClass={cs.CL},
      url={https://arxiv.org/abs/2402.03300},
}

@inproceedings{HINT-SD,
  title = {{HINT-SD}: Targeted Hindsight Self-Distillation for Long-Horizon Agents},
  author = {Yeo, Woongyeong and Choi, Yumin and Ki, Taekyung and Hwang, Sung Ju},
  booktitle = {Findings of the Association for Computational Linguistics: EMNLP 2026},
  pages = {3227--3239},
  year = {2026},
  publisher = {Association for Computational Linguistics},
  doi = {10.18653/2026.findings-emnlp.153},
  url = {https://aclanthology.org/2026.findings-emnlp.153/}
}

@misc{RLSD,
      title={Self-Distilled {RLVR}},
      author={Chenxu Yang and Chuanyu Qin and Qingyi Si and Minghui Chen and Naibin Gu and Dingyu Yao and Zheng Lin and Weiping Wang and Jiaqi Wang and Nan Duan},
      year={2026},
      eprint={2604.03128},
      archivePrefix={arXiv},
      primaryClass={cs.LG},
      url={https://arxiv.org/abs/2604.03128},
}

@misc{SDAR,
  title = {Self-Distilled Agentic Reinforcement Learning},
  author = {Lu, Zhengxi and Yao, Zhiyuan and Han, Zhuowen and Wang, Zi-Han and Wu, Jinyang and Gu, Qi and Cai, Xunliang and Lu, Weiming and Xiao, Jun and Zhuang, Yueting and Shen, Yongliang},
  year = {2026},
  eprint = {2605.15155},
  archivePrefix = {arXiv},
  primaryClass = {cs.LG},
  doi = {10.48550/arXiv.2605.15155},
  url = {https://arxiv.org/abs/2605.15155}
}

@misc{GIGPO,
      title={Group-in-Group Policy Optimization for {LLM} Agent Training},
      author={Lang Feng and Zhenghai Xue and Tingcong Liu and Bo An},
      year={2025},
      eprint={2505.10978},
      archivePrefix={arXiv},
      primaryClass={cs.LG},
      url={https://arxiv.org/abs/2505.10978},
}

@misc{Qwen2.5,
      title={{Qwen2.5} Technical Report},
      author={Qwen and An Yang and Baosong Yang and Beichen Zhang and Binyuan Hui and Bo Zheng and Bowen Yu and Chengyuan Li and Dayiheng Liu and Fei Huang and Haoran Wei and Huan Lin and Jian Yang and Jianhong Tu and Jianwei Zhang and Jianxin Yang and Jiaxi Yang and Jingren Zhou and Junyang Lin and Kai Dang and Keming Lu and Keqin Bao and Kexin Yang and Le Yu and Mei Li and Mingfeng Xue and Pei Zhang and Qin Zhu and Rui Men and Runji Lin and Tianhao Li and Tianyi Tang and Tingyu Xia and Xingzhang Ren and Xuancheng Ren and Yang Fan and Yang Su and Yichang Zhang and Yu Wan and Yuqiong Liu and Zeyu Cui and Zhenru Zhang and Zihan Qiu},
      year={2025},
      eprint={2412.15115},
      archivePrefix={arXiv},
      primaryClass={cs.CL},
      url={https://arxiv.org/abs/2412.15115},
}

@inproceedings{OPD,
  title = {On-Policy Distillation of Language Models: Learning from Self-Generated Mistakes},
  author = {Agarwal, Rishabh and Vieillard, Nino and Zhou, Yongchao and Stanczyk, Piotr and Garea, Sabela Ramos and Geist, Matthieu and Bachem, Olivier},
  booktitle = {International Conference on Learning Representations},
  year = {2024},
  url = {https://proceedings.iclr.cc/paper_files/paper/2024/hash/5be69a584901a26c521c2b51e40a4c20-Abstract-Conference.html}
}

@misc{AgentPRM,
      title={Process Reward Models for {LLM} Agents: Practical Framework and Directions},
      author={Sanjiban Choudhury},
      year={2025},
      eprint={2502.10325},
      archivePrefix={arXiv},
      primaryClass={cs.LG},
      url={https://arxiv.org/abs/2502.10325},
}

@article{DeepSeek-R1,
   title={{DeepSeek-R1} incentivizes reasoning in {LLMs} through reinforcement learning},
   volume={645},
   ISSN={1476-4687},
   url={http://dx.doi.org/10.1038/s41586-025-09422-z},
   DOI={10.1038/s41586-025-09422-z},
   number={8081},
   journal={Nature},
   publisher={Springer Science and Business Media LLC},
   author={Guo, Daya and Yang, Dejian and Zhang, Haowei and Song, Junxiao and Wang, Peiyi and Zhu, Qihao and Xu, Runxin and Zhang, Ruoyu and Ma, Shirong and Bi, Xiao and Zhang, Xiaokang and Yu, Xingkai and Wu, Yu and Wu, Z. F. and Gou, Zhibin and Shao, Zhihong and Li, Zhuoshu and Gao, Ziyi and Liu, Aixin and Xue, Bing and Wang, Bingxuan and Wu, Bochao and Feng, Bei and Lu, Chengda and Zhao, Chenggang and Deng, Chengqi and Ruan, Chong and Dai, Damai and Chen, Deli and Ji, Dongjie and Li, Erhang and Lin, Fangyun and Dai, Fucong and Luo, Fuli and Hao, Guangbo and Chen, Guanting and Li, Guowei and Zhang, H. and Xu, Hanwei and Ding, Honghui and Gao, Huazuo and Qu, Hui and Li, Hui and Guo, Jianzhong and Li, Jiashi and Chen, Jingchang and Yuan, Jingyang and Tu, Jinhao and Qiu, Junjie and Li, Junlong and Cai, J. L. and Ni, Jiaqi and Liang, Jian and Chen, Jin and Dong, Kai and Hu, Kai and You, Kaichao and Gao, Kaige and Guan, Kang and Huang, Kexin and Yu, Kuai and Wang, Lean and Zhang, Lecong and Zhao, Liang and Wang, Litong and Zhang, Liyue and Xu, Lei and Xia, Leyi and Zhang, Mingchuan and Zhang, Minghua and Tang, Minghui and Zhou, Mingxu and Li, Meng and Wang, Miaojun and Li, Mingming and Tian, Ning and Huang, Panpan and Zhang, Peng and Wang, Qiancheng and Chen, Qinyu and Du, Qiushi and Ge, Ruiqi and Zhang, Ruisong and Pan, Ruizhe and Wang, Runji and Chen, R. J. and Jin, R. L. and Chen, Ruyi and Lu, Shanghao and Zhou, Shangyan and Chen, Shanhuang and Ye, Shengfeng and Wang, Shiyu and Yu, Shuiping and Zhou, Shunfeng and Pan, Shuting and Li, S. S. and Zhou, Shuang and Wu, Shaoqing and Yun, Tao and Pei, Tian and Sun, Tianyu and Wang, T. and Zeng, Wangding and Liu, Wen and Liang, Wenfeng and Gao, Wenjun and Yu, Wenqin and Zhang, Wentao and Xiao, W. L. and An, Wei and Liu, Xiaodong and Wang, Xiaohan and Chen, Xiaokang and Nie, Xiaotao and Cheng, Xin and Liu, Xin and Xie, Xin and Liu, Xingchao and Yang, Xinyu and Li, Xinyuan and Su, Xuecheng and Lin, Xuheng and Li, X. Q. and Jin, Xiangyue and Shen, Xiaojin and Chen, Xiaosha and Sun, Xiaowen and Wang, Xiaoxiang and Song, Xinnan and Zhou, Xinyi and Wang, Xianzu and Shan, Xinxia and Li, Y. K. and Wang, Y. Q. and Wei, Y. X. and Zhang, Yang and Xu, Yanhong and Li, Yao and Zhao, Yao and Sun, Yaofeng and Wang, Yaohui and Yu, Yi and Zhang, Yichao and Shi, Yifan and Xiong, Yiliang and He, Ying and Piao, Yishi and Wang, Yisong and Tan, Yixuan and Ma, Yiyang and Liu, Yiyuan and Guo, Yongqiang and Ou, Yuan and Wang, Yuduan and Gong, Yue and Zou, Yuheng and He, Yujia and Xiong, Yunfan and Luo, Yuxiang and You, Yuxiang and Liu, Yuxuan and Zhou, Yuyang and Zhu, Y. X. and Huang, Yanping and Li, Yaohui and Zheng, Yi and Zhu, Yuchen and Ma, Yunxian and Tang, Ying and Zha, Yukun and Yan, Yuting and Ren, Z. Z. and Ren, Zehui and Sha, Zhangli and Fu, Zhe and Xu, Zhean and Xie, Zhenda and Zhang, Zhengyan and Hao, Zhewen and Ma, Zhicheng and Yan, Zhigang and Wu, Zhiyu and Gu, Zihui and Zhu, Zijia and Liu, Zijun and Li, Zilin and Xie, Ziwei and Song, Ziyang and Pan, Zizheng and Huang, Zhen and Xu, Zhipeng and Zhang, Zhongyu and Zhang, Zhen},
   year={2025},
   month=sep, pages={633–638} }

@inproceedings{SDPO,
  title = {Reinforcement Learning via Self-Distillation},
  author = {H{\"u}botter, Jonas and L{\"u}beck, Frederike and Behric, Lejs Deen and Baumann, Anton and Bagatella, Marco and Marta, Daniel and Hakimi, Ido and Shenfeld, Idan and Kleine Buening, Thomas and Guestrin, Carlos and Krause, Andreas},
  booktitle = {Proceedings of the 43rd International Conference on Machine Learning},
  series = {Proceedings of Machine Learning Research},
  volume = {306},
  pages = {48677--48721},
  year = {2026},
  publisher = {PMLR},
  url = {https://proceedings.mlr.press/v306/hubotter26a.html}
}

@misc{TRD,
      title={Trajectory-Refined Distillation},
      author={Li Jiang and Haoran Xu and Yichuan Ding and Amy Zhang},
      year={2026},
      eprint={2606.08432},
      archivePrefix={arXiv},
      primaryClass={cs.AI},
      url={https://arxiv.org/abs/2606.08432},
}

@misc{AHEAD,
      title={{AHEAD}: Adaptive Hindsight with Environment-Augmented Distillation for Agentic {RL}},
      author={Xiaolong Jin and Dingmin Wang and Vijay Lingam and Varun Kumar},
      year={2026},
      eprint={2608.24114},
      archivePrefix={arXiv},
      primaryClass={cs.AI},
      url={https://arxiv.org/abs/2608.24114},
}

@misc{OPD-Aha,
      title={{OPD-Aha}: From Linguistic Momentum to Visual Reflection in Multimodal On-Policy Distillation},
      author={Chenhao Qiu and Dawei Li and Yechao Zhang and Lei Gong and Zhen Tan},
      year={2026},
      eprint={2609.16459},
      archivePrefix={arXiv},
      primaryClass={cs.LG},
      url={https://arxiv.org/abs/2609.16459},
}

@misc{MOTAB,
      title={Backtracking When It Strays: Mitigating Dual Exposure Biases in {LLM} Reasoning Distillation},
      author={Bing Wang and Shaotian Yan and Chen Shen and kaiyuan liu and Sinan Fan and Ximing Li and Rui Miao and Xiaosong Yuan and Zhanming Shen and Jieping Ye},
      year={2026},
      eprint={2605.19433},
      archivePrefix={arXiv},
      primaryClass={cs.CL},
      url={https://arxiv.org/abs/2605.19433},
}

@misc{Skill-SD,
  title = {{Skill-SD}: Skill-Conditioned Self-Distillation for Multi-turn {LLM} Agents},
  author = {Wang, Hao and Wang, Guozhi and Xiao, Han and Zhou, Yufeng and Pan, Yue and Wang, Jichao and Xu, Ke and Wen, Yafei and Ruan, Xiaohu and Chen, Xiaoxin and Qi, Honggang},
  year = {2026},
  eprint = {2604.10674},
  archivePrefix = {arXiv},
  primaryClass = {cs.LG},
  doi = {10.48550/arXiv.2604.10674},
  url = {https://arxiv.org/abs/2604.10674}
}

@misc{RAGEN,
      title={{RAGEN}: Understanding Self-Evolution in {LLM} Agents via Multi-Turn Reinforcement Learning},
      author={Zihan Wang and Kangrui Wang and Qineng Wang and Pingyue Zhang and Linjie Li and Zhengyuan Yang and Xing Jin and Kefan Yu and Minh Nhat Nguyen and Licheng Liu and Eli Gottlieb and Yiping Lu and Kyunghyun Cho and Jiajun Wu and Li Fei-Fei and Lijuan Wang and Yejin Choi and Manling Li},
      year={2025},
      eprint={2504.20073},
      archivePrefix={arXiv},
      primaryClass={cs.LG},
      url={https://arxiv.org/abs/2504.20073},
}

@misc{Relay-OPD,
      title={Pass the Baton: Trajectory-Relayed On-Policy Distillation},
      author={Haolei Xu and Xiaowen Xu and Haiwen Hong and Zixuan Ni and Hongxing Li and Yiwen Qiu and Weiming Lu and Yongliang Shen},
      year={2026},
      eprint={2607.26057},
      archivePrefix={arXiv},
      primaryClass={cs.CL},
      url={https://arxiv.org/abs/2607.26057},
}

@inproceedings{OPSD,
  title = {Self-Distilled Reasoner: On-Policy Self-Distillation for Large Language Models},
  author = {Zhao, Siyan and Xie, Zhihui and Liu, Mengchen and Huang, Jing and Pang, Guan and Chen, Feiyu and Grover, Aditya},
  booktitle = {Proceedings of the 43rd International Conference on Machine Learning},
  series = {Proceedings of Machine Learning Research},
  volume = {306},
  pages = {162433--162448},
  year = {2026},
  publisher = {PMLR},
  url = {https://proceedings.mlr.press/v306/zhao26be.html}
}

@inproceedings{xin2026agreementtrap,
  title = {Escaping the {KL} Agreement Trap in On-Policy Distillation},
  author = {Xin, Haoran and Zhao, Anhao and Sun, Ying and Li, Jin and Shen, Xiaoyu and Xiong, Hui},
  booktitle = {Proceedings of the 2026 Conference on Empirical Methods in Natural Language Processing},
  pages = {41418--41431},
  year = {2026},
  publisher = {Association for Computational Linguistics},
  doi = {10.18653/2026.emnlp-main.1817},
  url = {https://aclanthology.org/2026.emnlp-main.1817/}
}

@misc{SeeNavAgent,
      title={{SeeNav-Agent}: Enhancing Vision-Language Navigation with Visual Prompt and Step-Level Policy Optimization},
      author={Zhengcheng Wang and Zichuan Lin and Yijun Yang and Haobo Fu and Deheng Ye},
      year={2026},
      eprint={2512.02631},
      archivePrefix={arXiv},
      primaryClass={cs.LG},
      url={https://arxiv.org/abs/2512.02631},
}

@misc{EmbodiedBench,
      title={{EmbodiedBench}: Comprehensive Benchmarking Multi-modal Large Language Models for Vision-Driven Embodied Agents},
      author={Rui Yang and Hanyang Chen and Junyu Zhang and Mark Zhao and Cheng Qian and Kangrui Wang and Qineng Wang and Teja Venkat Koripella and Marziyeh Movahedi and Manling Li and Heng Ji and Huan Zhang and Tong Zhang},
      year={2025},
      eprint={2502.09560},
      archivePrefix={arXiv},
      primaryClass={cs.AI},
      url={https://arxiv.org/abs/2502.09560},
}

@misc{GenEvolve,
  title={{GenEvolve}: Self-Evolving Image Generation Agents via Tool-Orchestrated Visual Experience Distillation},
  author={Chen, Sixiang and Xing, Zhaohu and Ye, Tian and Geng, Xinyu and Lin, Yunlong and Lai, Jianyu and He, Xuanhua and Zhai, Fuxiang and Gao, Jialin and Zhu, Lei},
  year={2026},
  eprint={2605.21605},
  archivePrefix={arXiv},
  url={https://arxiv.org/abs/2605.21605}
}

@misc{qwenimage,
      title={{Qwen-Image} Technical Report},
      author={Chenfei Wu and Jiahao Li and Jingren Zhou and Junyang Lin and Kaiyuan Gao and Kun Yan and Sheng-ming Yin and Shuai Bai and Xiao Xu and Yilei Chen and Yuxiang Chen and Zecheng Tang and Zekai Zhang and Zhengyi Wang and An Yang and Bowen Yu and Chen Cheng and Dayiheng Liu and Deqing Li and Hang Zhang and Hao Meng and Hu Wei and Jingyuan Ni and Kai Chen and Kuan Cao and Liang Peng and Lin Qu and Minggang Wu and Peng Wang and Shuting Yu and Tingkun Wen and Wensen Feng and Xiaoxiao Xu and Yi Wang and Yichang Zhang and Yongqiang Zhu and Yujia Wu and Yuxuan Cai and Zenan Liu},
      year={2025},
      eprint={2508.02324},
      archivePrefix={arXiv},
      primaryClass={cs.CV},
      url={https://arxiv.org/abs/2508.02324},
}

@misc{Qwen2.5-VL,
      title={{Qwen2.5-VL} Technical Report},
      author={Shuai Bai and Keqin Chen and Xuejing Liu and Jialin Wang and Wenbin Ge and Sibo Song and Kai Dang and Peng Wang and Shijie Wang and Jun Tang and Humen Zhong and Yuanzhi Zhu and Mingkun Yang and Zhaohai Li and Jianqiang Wan and Pengfei Wang and Wei Ding and Zheren Fu and Yiheng Xu and Jiabo Ye and Xi Zhang and Tianbao Xie and Zesen Cheng and Hang Zhang and Zhibo Yang and Haiyang Xu and Junyang Lin},
      year={2025},
      eprint={2502.13923},
      archivePrefix={arXiv},
      primaryClass={cs.CV},
      url={https://arxiv.org/abs/2502.13923},
}
}
\clearpage
\maketitlesupplementary
\appendix
\begingroup

\raggedbottom
\makeatletter
\setlength{\@fptop}{0pt}
\setlength{\@dblfptop}{0pt}
\makeatother
\definecolor{AppTabHeader}{HTML}{F0EDF5}
\definecolor{AppTabGroup}{gray}{0.94}
\newcolumntype{\AppLeft}[1]{>{\raggedright\arraybackslash}p{#1}}
\newcolumntype{\AppRight}[1]{>{\raggedleft\arraybackslash}p{#1}}
\newcommand{\AppTabSetup}{%
  \centering\small
  \renewcommand{\arraystretch}{1.12}%
  \setlength{\tabcolsep}{2.2pt}%
  \setlength{\aboverulesep}{1.25pt}%
  \setlength{\belowrulesep}{1.25pt}%
  \captionsetup{position=top,justification=raggedright,singlelinecheck=false,skip=4pt}}
\newcommand{\AppTabSection}[2]{%
  \multicolumn{#1}{l}{\cellcolor{AppTabGroup}\textbf{#2}}\\}

\definecolor{AppPromptPolicy}{HTML}{3D5875}
\definecolor{AppPromptAnnotator}{HTML}{70546D}
\definecolor{AppPromptAnalyzer}{HTML}{38645E}
\definecolor{AppPromptLabelBrown}{HTML}{946C50}

\newcommand{\AppPromptLabelFace}{%
  \color{AppPromptLabelBrown}\usefont{T1}{ptm}{m}{sc}\fontsize{7.9}{9}\selectfont}

\newenvironment{AppPromptPanel}[3]{%
  \par\nopagebreak[4]\addvspace{7pt}\noindent
  \begin{minipage}{\linewidth}%
  \colorlet{AppPromptInk}{#1}%
  \setlength{\fboxsep}{0pt}%
  \setlength{\parindent}{0pt}\setlength{\parskip}{0pt}%
  \noindent\colorbox{AppPromptInk!9}{\makebox[\linewidth][l]{%
    {\color{AppPromptInk}\rule[-3pt]{0.8pt}{13pt}}\hspace{7.2pt}%
    {\color{black}\usefont{T1}{ptm}{m}{n}\fontsize{8.6}{10}\selectfont #2}%
    \hfill{\color{AppPromptInk}\fontencoding{T1}\fontfamily{ptm}%
      \fontseries{m}\fontshape{sc}\fontsize{8.3}{9}\selectfont #3}%
    \hspace{6pt}}}\par
  \vspace{2pt}%
}{%
  \par\vspace{2pt}{\color{AppPromptInk!35}\hrule height .45pt}%
  \end{minipage}\par\addvspace{7pt}}

\newcommand{\AppPromptRow}[2]{%
  \noindent\hspace*{6pt}%
  \parbox[t]{42pt}{\raggedright\leavevmode\AppPromptLabelFace\strut #1}%
  \hspace{5pt}%
  \parbox[t]{\dimexpr\linewidth-59pt\relax}{\raggedright
    \rmfamily\fontsize{8.8}{10.1}\selectfont\strut #2\strut\par}\par}
\newcommand{\AppPromptToken}[1]{%
  {\color{AppPromptInk}\ttfamily\fontsize{8.2}{9.6}\selectfont #1}}
\newcommand{\AppPromptDivider}{%
  \par\vskip2.1pt\nointerlineskip
  \moveright6pt\vbox{\color{AppPromptInk!22}\hrule height .35pt width \dimexpr\linewidth-12pt\relax}%
  \vskip1.8pt\nointerlineskip}
\newcommand{\AppPromptKey}[1]{\textcolor{AppPromptInk}{\textbf{\char34 #1\char34}}}

\section*{Overview}
This supplementary material provides implementation details and additional analyses of ReActOPSD. Section~\ref{app:results-overview} describes the benchmarks and evaluation protocols. Section~\ref{app:setup-details} details supervised data construction, two-stage training configurations, and teacher prompts. Section~\ref{app:diagnostics} presents scoring diagnostics, training dynamics, and controlled reconsideration interventions. Section~\ref{app:generalization} describes unseen-environment evaluation and cross-domain adaptations. Section~\ref{app:qualitative} expands the qualitative comparisons across five benchmarks.

\section{Experimental Setup}
\label{app:results-overview}

The three text-based interactive benchmarks use Qwen2.5-1.5B/3B-Instruct as backbones. This section details the evaluation protocols for the results in Table~\ref{tab:main_results}. Section~\ref{app:setup-details} describes supervised data and training configurations; Section~\ref{app:generalization} covers the visual navigation and image-generation adaptations.
\subsection{Benchmarks and Evaluation Protocols}
\label{app:benchmarks}

\paragraph{ALFWorld.}
We use the official ALFWorld seen- and unseen-environment splits, whose evaluation sets contain 140 and 134 tasks, respectively. The policy selects commands based on the current textual observation; TextWorld executes the actions and returns feedback. Each task is evaluated once and is considered successful if the environment goal is satisfied within the interaction budget. Success rate (SR) is the proportion of successful tasks among all evaluation tasks. Table~\ref{tab:app-text-evaluation} lists the interaction budgets and decoding configurations for the text benchmarks.

\paragraph{WebShop.}
The evaluation set contains 1,000 products and 140 shopping goals across five categories: beauty, electronics, fashion, garden, and grocery. The training set contains 6,765 tasks, excluding those in the same families as the evaluation goals based on instructions, attributes, and options; training and evaluation nevertheless share the product catalog. We use the environment's native purchase reward:
\[
r = r_{\mathrm{type}}\,\frac{a + o + \mathbb{I}[\mathrm{price} \leq p_{\max}]}{A + O + 1}.
\]
Here, $A$ and $O$ are the numbers of attributes and options required by the goal, respectively, and $a$ and $o$ are the corresponding matched counts; $r_{\mathrm{type}}$ is the product-type matching coefficient, and $p_{\max}$ is the target price limit. Score is the mean task reward multiplied by 100, and SR is the proportion of tasks receiving full reward. Invalid-action penalties apply only during training and are excluded from the evaluation metrics.

\paragraph{Search-QA.}
We use the merged data released with Search-R1, comprising 169,615 training questions and 51,713 test questions. Evaluation covers NQ, TriviaQA, PopQA, HotpotQA, 2WikiMultiHopQA, MuSiQue, and Bamboogle. Training and evaluation share the Wiki18 corpus and an E5-base-v2 retrieval index. Each retrieval returns the top 3 ranked passages, and intermediate retrieval steps receive no separate reward.

Evaluation extracts the last complete answer block from the model output. Predictions and reference answers, including aliases, are normalized for case, stripped of English punctuation and articles, and have excess whitespace collapsed before exact match (EM) is computed. Outputs without a complete answer block are marked incorrect. Avg.\ denotes the macro-average EM across the seven datasets, rather than an average weighted by sample counts. The checkpoint after online update 150 is fixed in advance and evaluated on the full test set.

\begin{table}[t]
\AppTabSetup
\caption{\textbf{Evaluation protocols for the text benchmarks.} An interaction turn comprises a policy decision and environment feedback. Both prompt and response token limits apply to each decision.}
\label{tab:app-text-evaluation}
\begin{tabular}{\AppLeft{\dimexpr\linewidth-.182\linewidth-.170\linewidth-.190\linewidth-8\tabcolsep\relax}%
                  \AppRight{.182\linewidth}\AppRight{.170\linewidth}\AppRight{.190\linewidth}}
  \toprule
  \rowcolor{AppTabHeader}
  \textbf{Setting} & \textbf{ALFWorld} & \textbf{WebShop} & \textbf{Search-QA}\\
  \midrule
  Max. decisions & 50 & 15 & 4\\
  History window (turns) & 2 & 2 & 4\\
  \addlinespace[2pt]
  Prompt limit (tokens) & 2,048 & 4,096 & 4,096\\
  Response limit (tokens) & 512 & 512 & 512\\
  \addlinespace[2pt]
  Decoding & Sampling & Sampling & Greedy\\
  Temperature & 0.4 & 0.4 & 0\\
  \bottomrule
\end{tabular}

\end{table}

\section{Implementation Details}
\label{app:setup-details}

\subsection{Trajectory Collection and SFT Data Construction}
\label{app:data-construction}

\paragraph{Trajectory collection.}
We use the Qwen2.5-3B base model to collect autonomous policy trajectories on the training tasks of ALFWorld and WebShop. At each decision step, the policy generates reasoning followed by an action. ALFWorld actions are selected from the admissible commands in the current state; WebShop actions correspond to search or click operations on the current page. After the environment executes an action, its feedback is incorporated into subsequent context until the task terminates or the interaction budget is exhausted. Search-QA trajectories are sampled at temperature $0.4$, without artificially injecting erroneous reasoning or reconsideration markers.

\paragraph{Decision extraction.}
We split complete trajectories into decision-level records, each containing the pre-action context, original reasoning, sampled action, and corresponding environment state. Records that are truncated, incompletely formatted, or contain unparseable actions are excluded before annotation. The source task identifier is retained with each record for training--validation splitting and reference-action validation.

\paragraph{Reasoning reliability annotation.}
All three benchmarks use GLM-5.3-Flash to initially annotate the original reasoning. The annotator receives only the pre-action context $h_i$ and original reasoning $r_i$, without access to the subsequent sampled action, future environment feedback, or task return. Reasoning containing an uncorrected substantive error that could mislead the next decision is labeled Bad ($b_i=1$); when no such error is identified, it is labeled Good ($b_i=0$). Records with insufficient evidence or material ambiguity are labeled Ignore and excluded from the supervised data. Good indicates only that no such reasoning error was identified; it does not guarantee that the subsequent action is correct or that the task succeeds. Initially labeled Bad examples in Search-QA undergo additional individual review. Section~\ref{app:prompt-templates} provides the core annotation prompt.

\paragraph{Reference-action construction.}
For Good examples, the original sampled action is retained as the supervision target. For Bad examples, GLM-5.3-Flash constructs reference corrective actions from the pre-action context, while the original erroneous reasoning is retained. ALFWorld reference actions must belong to the admissible command set in that state, and WebShop reference actions must correspond to operations available on the current page. Search-QA reference actions are constructed solely from the evidence visible at the decision point: answer when the evidence is sufficient; otherwise, retrieve missing information if the remaining interaction budget permits. Records for which no reliable reference action can be determined are excluded from the corrective examples.

\paragraph{SFT example construction.}
After reasoning annotation and target-suffix validation, we construct the final supervised datasets from fixed example lists. For Good examples, the target suffix consists of the original sampled action and EOS; for Bad examples, it consists of \texttt{<RETHINK>}, the reference corrective action, and EOS, in that order. Both groups retain the original reasoning, with annotation explanations and correction rationales excluded from the student input. Both backbone sizes share the same supervised data. Table~\ref{tab:app-sft-recipes} lists the dataset sizes, and each global batch has a fixed Good:Bad ratio of $5{:}3$. ALFWorld training and validation are separated by task; WebShop and Search-QA follow the evaluation isolation rules in Section~\ref{app:benchmarks}.

\subsection{Two-stage Training Configuration}
\label{app:training-details}

\paragraph{First stage: Supervised initialization.}
Starting from the instruction-tuned backbone, we perform full-parameter SFT to jointly learn reconsideration decisions and subsequent action generation. Let $u_i^\star$ be the target suffix constructed in Section~\ref{app:data-construction}, $M=\texttt{<RETHINK>}$, and $g_i=\pi_\theta(M\mid h_i,r_i)$ the probability of generating the reconsideration marker at the end of the original reasoning. The joint objective for the first stage is
\begin{equation}
\label{eq:app-init-loss}
\begin{aligned}
\mathcal L_{\mathrm{init}}
&=\mathbb E_i\!\left[\ell_{\mathrm{suffix},i}
+\lambda_b\ell_{\mathrm{BCE},i}\right],\\
\ell_{\mathrm{suffix},i}
&=-\frac{1}{|u_i^\star|}\log\pi_\theta(u_i^\star\mid h_i,r_i),\\
\ell_{\mathrm{BCE},i}
&=-b_i\log g_i-(1-b_i)\log(1-g_i).
\end{aligned}
\end{equation}
We set $\lambda_b=0.1$. The suffix loss is first normalized by the number of tokens in each target suffix, then averaged equally across decision examples. Action tags, the reconsideration marker in Bad examples, and EOS are supervised, while the pre-action context and original reasoning serve only as conditioning input. The binary cross-entropy loss is computed at the prediction position of the first suffix token, directly using the probability of marker $M$ in the full-vocabulary distribution, without an additional classification head.

The learning rate follows a cosine schedule after warmup. Table~\ref{tab:app-sft-recipes} lists the SFT checkpoints used to initialize the second stage, cosine schedule lengths, and warmup steps for each benchmark. Both training stages use AdamW with weight decay $0.01$.

\begin{table}[t]
\AppTabSetup
\caption{\textbf{First-stage training configuration.} Supervised data are counted as decision examples, and training schedules are measured in optimizer updates. The online start checkpoint denotes the SFT weights used in the second stage. Good and Bad are defined in Section~\ref{app:data-construction}.}
\label{tab:app-sft-recipes}
\begin{tabular}{\AppLeft{\dimexpr\linewidth-.182\linewidth-.170\linewidth-.190\linewidth-8\tabcolsep\relax}%
                  \AppRight{.182\linewidth}\AppRight{.170\linewidth}\AppRight{.190\linewidth}}
  \toprule
  \rowcolor{AppTabHeader}
  \textbf{Setting} & \textbf{ALFWorld} & \textbf{WebShop} & \textbf{Search-QA}\\
  \midrule
  \AppTabSection{4}{Supervised data}
  Good decisions & 10,000 & 7,500 & 4,000\\
  Bad decisions & 6,000 & 4,500 & 2,400\\
  \addlinespace[1pt]
  \AppTabSection{4}{Training schedule}
  Online init. checkpoint & 2,000 & 1,500 & 800\\
  Cosine schedule & 4,000 & 1,500 & 900\\
  Warmup steps & 400 & 150 & 150\\
  \addlinespace[1pt]
  \AppTabSection{4}{Shared optimization (full parameters)}
  LR / AdamW $\beta$ & \multicolumn{3}{r}{$2\times10^{-6}$ / $(0.9,0.95)$}\\
  Global batch & \multicolumn{3}{r}{8 (5 Good + 3 Bad)}\\
  Grad. clip / max. length & \multicolumn{3}{r}{1.0 / 8,192 tokens}\\
  Compute / master prec. & \multicolumn{3}{r}{BF16 / FP32}\\
  \bottomrule
\end{tabular}

\end{table}

\paragraph{Second stage: Sampling and teacher construction.}
At each online training iteration, the current policy first samples trajectories independently under the original context $h_i$. After interaction, local hints are constructed only for decisions in which the policy autonomously generated \texttt{<RETHINK>}. The teacher context $c_i$ consists of the original context and static task skills, augmented with a triggered decision's local hint if it passes validation. For decisions without a trigger or with an invalid hint, static skills are the only privileged information. Local hints affect only the teacher's hindsight scoring of sampled responses; they are not used during policy sampling and do not modify executed actions.

\paragraph{Scoring, gating, and parameter updates.}
The teacher uses the parameters $\theta_k$ from before the current online update to score the original sampled response token by token, caching the log-probabilities as fixed targets. During parameter updates, the student rescores the same sampled tokens and generation prefixes under the original context. Denoting the teacher and student log-probabilities by $t_{ij}$ and $s_{ij}$, respectively, we have
\[
\begin{aligned}
t_{ij}&=\operatorname{sg}\!\left[\log\pi_{\theta_k}(y_{ij}\mid c_i,y_{i,<j})\right],\\
s_{ij}&=\log\pi_\theta(y_{ij}\mid h_i,y_{i,<j}),\\
w_{ij}&=\operatorname{sg}\!\left[\sigma\!\left(\beta[t_{ij}-\operatorname{sg}(s_{ij})]\right)\right],\\
\mathcal L_{\mathrm{SD}}&=\left\langle w_{ij}[t_{ij}-s_{ij}]\right\rangle_m.
\end{aligned}
\]
Here, $y_{ij}$ is the response token for decision $i$ at position $j$, $\operatorname{sg}$ denotes stop-gradient, $\sigma$ is the sigmoid function, and $\langle\cdot\rangle_m$ denotes the mean over valid response tokens within a microbatch. With the teacher scores and gating weights held fixed, this objective has the same gradient as weighted negative log-likelihood on sampled tokens. A larger teacher-minus-student log-probability difference for a sampled token yields a higher distillation weight. The reconsideration marker determines which decisions can receive local hints, while token-level gating determines the distillation weights. They operate at different levels: all valid reasoning, reconsideration-marker, and action tokens contribute to online optimization, and untriggered decisions still receive teacher supervision based on static skills.

Combining this self-distillation objective with task-return optimization, reference-policy regularization, and entropy regularization yields the joint objective for the second stage:
\begin{equation}
\label{eq:app-online-loss}
\begin{aligned}
\mathcal L_{\mathrm{online}}
={}&\mathcal L_{\mathrm{GRPO}}+\lambda_{\mathrm{SD}}\mathcal L_{\mathrm{SD}}\\
&+\lambda_{\mathrm{ref}}\mathcal L_{\mathrm{ref}}-\lambda_H\overline H_\theta.
\end{aligned}
\end{equation}
Here, $\overline H_\theta$ is the mean entropy of the next-token distribution at valid response positions, and all terms use the same valid-response mask. Invalid-action format penalties are incorporated into the return before group-relative advantage normalization, rather than added as a separate loss term. GRPO uses dual clipping with a standard probability-ratio clipping interval of $[0.8,1.2]$ and a dual-clip coefficient of 3 for negative advantages. The reference policy is fixed to the model used to initialize the second stage. The term $\mathcal L_{\mathrm{ref}}$ computes $\exp(d)-d-1$ on sampled tokens, caps each token-level value at 10, and then takes the mean, where $d$ is the reference policy log-probability minus the current policy log-probability for that token.

Each sampling iteration is followed by one PPO epoch, for a total of 150 online updates. The distillation weight is $\lambda_{\mathrm{SD}}=0.01$, and the entropy weight is $\lambda_H=0.001$. Table~\ref{tab:app-online-recipes} details the reference regularization coefficients, sampling sizes, and batch configurations for each benchmark.

\begin{table}[t]
\AppTabSetup
\caption{\textbf{Second-stage training configuration.} Each iteration comprises trajectory sampling and a policy update. Sampling sizes count complete trajectories, PPO minibatches count valid single-step decision responses, and microbatch sizes are per GPU.}
\label{tab:app-online-recipes}
\begin{tabular}{\AppLeft{\dimexpr\linewidth-.182\linewidth-.170\linewidth-.190\linewidth-8\tabcolsep\relax}%
                  \AppRight{.182\linewidth}\AppRight{.170\linewidth}\AppRight{.190\linewidth}}
  \toprule
  \rowcolor{AppTabHeader}
  \textbf{Setting} & \textbf{ALFWorld} & \textbf{WebShop} & \textbf{Search-QA}\\
  \midrule

  \AppTabSection{4}{Trajectory sampling}
  Tasks per iteration & 16 & 16 & 128\\
  Trajectories per task & 8 & 8 & 8\\
  Trajectories per iteration & 128 & 128 & 1,024\\
  \addlinespace[1pt]

  \AppTabSection{4}{Policy updates}
  PPO minibatch & 256 & 64 & 256\\
  Policy microbatch/GPU & 32 & 4 & 16\\
  LR warmup steps & 0 & 0 & 15\\
  \addlinespace[1pt]

  \AppTabSection{4}{Regularization and penalties}
  Reference weight $\lambda_{\mathrm{ref}}$ & 0.01 & 0.01 & 0.001\\
  Invalid-act. penalty $\lambda_{\mathrm{fmt}}$ & 0.1 & 0.1 & 0.01\\
  \addlinespace[1pt]

  \AppTabSection{4}{Shared optimization}
  LR / AdamW $\beta$ & \multicolumn{3}{r}{$10^{-6}$ / $(0.9,0.999)$}\\
  Sampling temperature & \multicolumn{3}{r}{1.0}\\
  Distill. / entropy weights & \multicolumn{3}{r}{0.01 / 0.001}\\
  Gate sensitivity $\beta$ & \multicolumn{3}{r}{5}\\
  \bottomrule
\end{tabular}
\end{table}

\subsection{Teacher and Prompt Construction}
\label{app:prompt-templates}

\paragraph{Interaction and annotation prompts.}
The policy context comprises the task instruction, recent interaction history, and current observation. All three text benchmarks use a response protocol with reasoning followed by an action: selecting an action from the current admissible command set in ALFWorld, searching or clicking in WebShop, and retrieving or answering in Search-QA. The core policy instructions specifying the reasoning and action format are shown below:

\begin{AppPromptPanel}{AppPromptPolicy}{Reasoning and Action}{Policy}
  \AppPromptRow{Reasoning}{You should first \textbf{reason step-by-step} about the current situation. This reasoning process MUST be enclosed within \mbox{\AppPromptToken{<think> </think>}} tags.}
  \AppPromptDivider
  \AppPromptRow{Action}{Once you've finished your reasoning, you should choose an \textbf{admissible action} for current step and present it within \mbox{\AppPromptToken{<action> </action>}} tags.}
\end{AppPromptPanel}

Offline annotation assesses the reliability of the original reasoning given the information available at the decision point, rather than inferring reasoning labels from subsequent action outcomes. The annotator's information-access constraints and core criterion are shown below:

\begin{AppPromptPanel}{AppPromptAnnotator}{Reasoning Reliability Assessment}{Annotator}
  \AppPromptRow{Inputs}{No sampled action after R, previous label, Oracle, future feedback or other record is available.}
  \AppPromptDivider
  \AppPromptRow{Criterion}{\textbf{Assess reasoning}, not whether the next action will succeed.}
\end{AppPromptPanel}

\paragraph{Static skills and local hints.}
Static task skills follow SDAR's fixed skill library and are matched by task type: household task rules for ALFWorld, shopping-goal rules for WebShop, and direct retrieval, multi-hop retrieval, and entity-comparison rules for Search-QA. The GRPO+OPSD, SDAR, and ReActOPSD configurations that use static skills share the same skill source.

During online training, policy-generated reconsideration markers determine the target decisions for external API calls. For example, at update 150 on ALFWorld, a set of 100 ordinary ReActOPSD decisions included 20 that actually used local hints. The API receives the complete interaction trajectory, together with the pre-action observation and available operations for the target decision. Subsequent feedback is used to identify problems, but the suggested action must be executable in the state at the target decision. We use GLM-5.3-Flash and require step-indexed JSON, with each hint containing a suggested action and a brief rationale. The program validates the step index, output format, and action legality. Hints that fail validation are excluded from the teacher context, which still uses static skills. The core ALFWorld hint instruction and a local hint example are shown below:

\begin{AppPromptPanel}{AppPromptAnalyzer}{Local Action Hint (ALFWorld)}{External API}
  \AppPromptRow{Selection}{Choose the next command \textbf{EXACTLY} from that snapshot's \AppPromptToken{admissible\_actions}.}
  \par\vspace{2pt}\nointerlineskip
  \noindent\hspace*{6pt}\colorbox{AppPromptInk!6}{%
    \begin{minipage}{\dimexpr\linewidth-12pt\relax}
      \setlength{\leftskip}{5pt}\setlength{\rightskip}{5pt}%
      \vspace{2.5pt}%
      {\color{AppPromptInk}\sffamily\bfseries\fontsize{7.4}{8.8}\selectfont
        {\AppPromptLabelFace Output format}\hfill{\fontfamily{cmtt}\fontencoding{T1}\mdseries\selectfont JSON}\par}%
      {\ttfamily\fontsize{7.9}{9.1}\selectfont\frenchspacing
        \{\AppPromptKey{hints}: \{\AppPromptKey{STEP}:\par
        \hspace*{1em}\mbox{\char34 Next command: \char39 COMMAND\char39. Brief guidance.\char34}\par
        \}\}\par}%
      \vspace{2.3pt}%
    \end{minipage}}\par
\end{AppPromptPanel}
\begin{AppPromptPanel}{AppPromptAnalyzer}{Local Hint Example}{ALFWorld}
  \AppPromptRow{Task}{Examine the bowl with the desklamp.}
  \AppPromptDivider
  \AppPromptRow{State}{At desk 1; bowl 1 was picked up earlier and is still held. Desklamp 1 is visible on desk 1. Repeated examination has not changed this state. The current command set includes \AppPromptToken{use desklamp 1}.}
  \AppPromptDivider
  \AppPromptRow{Hint}{\AppPromptToken{Next command: 'use desklamp 1'.} You are holding bowl 1 and the desklamp is on desk 1; turning it on is the required action to examine the bowl with the desklamp.}
\end{AppPromptPanel}

Static skills and validated local hints are privileged information available only during training and used solely for teacher scoring; the student cannot access them during trajectory sampling or deployment.

\subsection{Baselines and Ablation Settings}
\label{app:baseline-details}

\paragraph{Baseline alignment.}
Vanilla directly evaluates the corresponding instruction-tuned backbone without task-specific post-training. At each model size, the text-based post-training methods use the same task lists, a budget of 150 online updates, and the same final-checkpoint evaluation protocol, with identical interaction budgets and decoding configurations. Each method retains its own implementation's objective, teacher construction, and method-specific sampling and optimization hyperparameters. For the text benchmarks, all post-training results come from a single training run, and each method is evaluated once. Navigation baseline settings are described in Section~\ref{app:navigation-transfer}.

\paragraph{Ablation settings.}
We conduct component ablations on ALFWorld using the 3B backbone. All variants share the online training budget and evaluation protocol. Each variant involving SFT initializes online training from its own checkpoint at optimizer step 2,000. During evaluation, all policies interact autonomously without external hints. The three variants are defined below.

\textbf{w/o Ref Act.} This variant removes the reference-action suffix loss for Bad examples, retains reconsideration-marker supervision, and reruns SFT with the modified objective. During online training, policy-generated markers still determine the target decisions for local hints, testing the contribution of reference-action supervision to reconsideration learning.

\textbf{w/o SFT.} This variant skips supervised initialization and starts online training directly from the instruction-tuned backbone. An external API identifies erroneous decisions from complete trajectories and provides local hints, without inserting reconsideration markers into sampled responses or modifying executed actions. This variant examines the effect of relying solely on external hindsight guidance without reconsideration initialization.

\textbf{w/o Loc Hint.} This variant retains the full SFT objective, static task skills, and online self-distillation, removing only decision-level local hints to test the additional contribution of local teacher guidance.

\section{Additional Mechanistic Analyses}
\label{app:diagnostics}

This section further examines reasoning-induced action lock-in and the reconsideration mechanism on ALFWorld. We first analyze how shared prefixes affect action scores, then examine the learning of selective triggering and corrective action continuations, and finally evaluate action recovery using fixed erroneous prefixes and marker interventions. Except for the training dynamics analyses, all diagnostics involving post-trained models use 3B checkpoints after online update 150.
\subsection{Action-level Supervision and Prefix Dependence}
\label{app:prefix-diagnostics}

\paragraph{Score gaps at reasoning and action positions.}
We select 200 fixed decisions from archived GRPO+OPSD trajectories, retaining the original reasoning and action for each record. The student scores them using the original context, while the teacher additionally receives static task skills. Both compute log probabilities for the same sampled tokens conditioned on their generation prefixes. We measure the score gap as the absolute difference in log probabilities, average over tokens separately within reasoning and action content, and then average equally across decisions. Protocol tags, reconsideration markers, and termination tokens are excluded.

The mean score gaps at reasoning and action positions are $0.2340$ and $0.0346$\,nat/token, respectively, as shown in Figure~\ref{fig:prefix-diagnostics} (top); the latter is approximately $1/6.8$ of the former. This indicates that, under shared student-generated prefixes, privileged information has a relatively limited effect on scores for sampled action tokens. To complement this magnitude-based analysis, we examine the teacher's preference for reference actions under different reasoning prefixes.

\paragraph{Paired prefix intervention in a fixed state.}
To isolate the effect of the reasoning prefix on action preferences, we select a fixed knife-cleaning state: the agent is at countertop 2, knife 3 remains on the countertop, and the reference action is \texttt{take knife 3 from countertop 2}. We hold the interaction history, admissible candidate actions, and static teacher skills fixed, varying only the reasoning before the action to construct three conditions: correct, removed, and erroneous reasoning. Teacher and student probabilities are normalized over the admissible actions in this state. Figure~\ref{fig:prefix-diagnostics} (bottom) shows that erroneous reasoning reduces both probabilities for the reference action to below $4\%$. Removing the reasoning raises the teacher's probability to $59.14\%$, above the student's $22.11\%$. This paired experiment in a single state shows that an erroneous reasoning prefix can constrain both the student's action preferences and the teacher's corrective guidance.

\paragraph{Action-level score gaps with local hints.}
To examine reconsideration decisions that receive local hints, we select 100 decisions each from GRPO+OPSD and ReActOPSD, using the same action-score-gap aggregation protocol. In the ReActOPSD group, the policy naturally triggers \texttt{<RETHINK>} and validated local hints enter the teacher context. Neither group is selected by task outcome or score-gap magnitude. The mean action-score gaps for GRPO+OPSD and ReActOPSD are $0.0392$ and $0.1320$\,nat/token, respectively, with the latter approximately 3.37 times the former (Figure~\ref{fig:teaser}). This unpaired comparison characterizes the larger action-level scoring signals observed under hint-enriched reconsideration.

\subsection{Learning Selective Rethinking}
\label{app:rethink-diagnostics}

\paragraph{Learning when to reconsider.}
To examine whether the model learns selective reconsideration, we track first-stage training with Qwen2.5-1.5B-Instruct as the backbone, evaluating 704 fixed decisions from held-out tasks. Let $M$ denote \texttt{<RETHINK>}. We record the marker probability $\pi_\theta(M\mid h_i,r_i)$ at the end of the original reasoning every 10 optimizer steps. Figure~\ref{fig:trigger-probability} visualizes 128 Good and 128 Bad records selected with stratification by task. As training progresses, the Bad group's marker probabilities increasingly separate from those of the Good group, indicating that the model develops selective triggering based on the reliability of the original reasoning, rather than generating the reconsideration marker unconditionally.

\paragraph{Learning corrective action continuations.}
Learning when to trigger reconsideration alone does not guarantee action recovery. To examine whether the model also learns corrective action continuations after reconsideration, we intervene by inserting the marker at SFT optimizer steps 0, 500, 1,000, and 2,000. For each record, we fix the pre-action context, original reasoning, and candidate action set and compare the model's preference for the reference action with and without $M$. The candidate set contains the currently admissible actions, the original sampled action, and the reference action. We sum token log probabilities over the complete action suffix, including action tags and termination tokens, without length normalization, then normalize over candidates to obtain $\tilde P_\theta$. The reference action $a_i^{\mathrm{ref}}$ is the original sampled action $a_i^{\mathrm{src}}$ for Good examples and the reference corrective action $a_i^\star$ for Bad examples. We define the change in reference-action log-odds after marker insertion as
\begin{equation}
\label{eq:app-log-odds-shift}
\begin{aligned}
 \Delta\operatorname{LogOdds}_i
 ={}&\log\frac{\tilde{P}_\theta(a_i^{\mathrm{ref}}\mid h_i,r_i,M)}{1-\tilde{P}_\theta(a_i^{\mathrm{ref}}\mid h_i,r_i,M)}\\
    &-\log\frac{\tilde{P}_\theta(a_i^{\mathrm{ref}}\mid h_i,r_i)}{1-\tilde{P}_\theta(a_i^{\mathrm{ref}}\mid h_i,r_i)}.
\end{aligned}
\end{equation}
Figure~\ref{fig:appendix-action-shift} shows that, as SFT progresses, inserting the marker increasingly strengthens the Bad group's preference for the reference corrective action, while the Good group's preference for the original sampled action decreases. These results indicate that the marker gradually becomes associated with redirection of the action-continuation distribution, rather than serving solely as a formatting token. The different changes in the two groups also underscore the importance of selective triggering.

\begin{figure}[!t]
\centering
\includegraphics[width=\columnwidth]{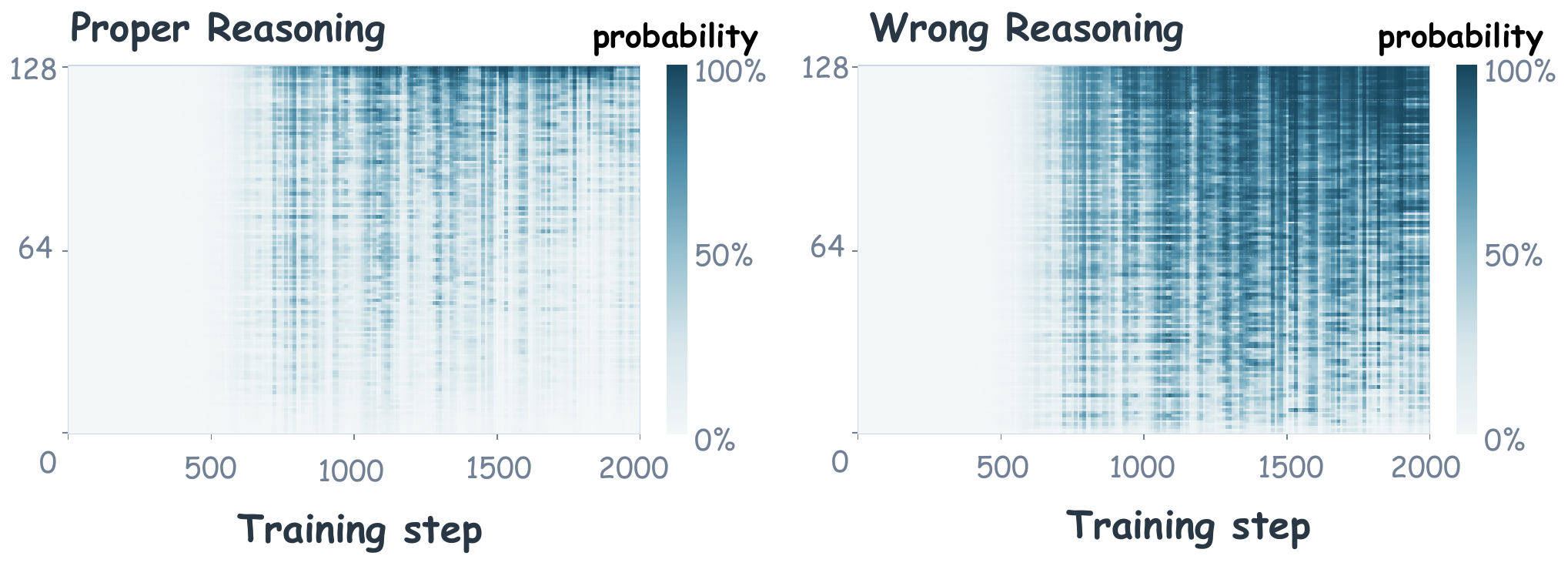}
\caption{\textbf{Learning selective reconsideration in the first stage.} The backbone is Qwen2.5-1.5B-Instruct. Each row represents a fixed decision, with 128 records each for Good (left) and Bad (right). Color represents the marker probability $\pi_\theta(M\mid h_i,r_i)$ at the end of the original reasoning, measured every 10 optimizer steps.}
\label{fig:trigger-probability}
\end{figure}

\begin{figure}[!t]
\centering
\includegraphics[width=\columnwidth]{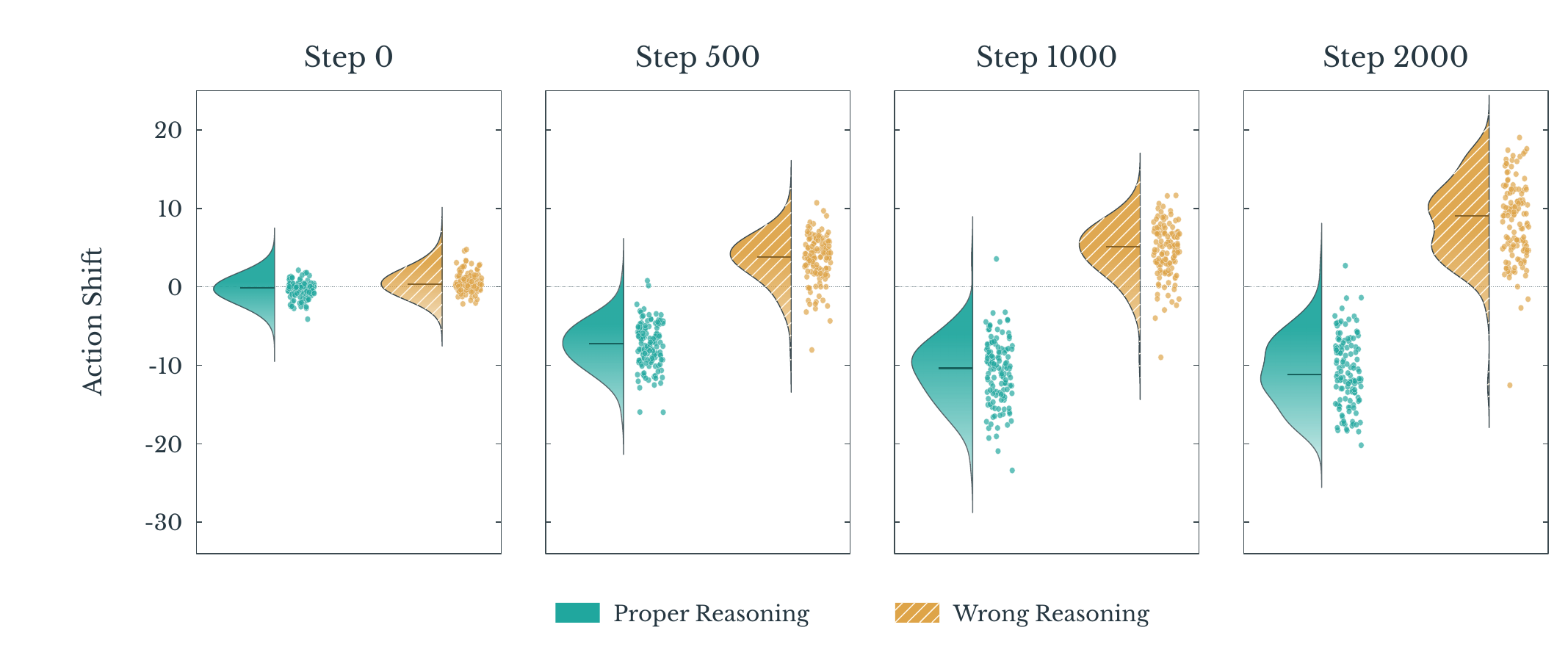}
\caption{\textbf{Effect of reconsideration marker insertion on reference-action preferences.} Using the same model and 256 records as in Fig.~\ref{fig:trigger-probability}, we compute Eq.~\eqref{eq:app-log-odds-shift} at SFT steps 0, 500, 1,000, and 2,000. Positive and negative values indicate increased and decreased preference for the reference action after marker insertion, respectively. The reference actions for Good and Bad are the original sampled action and the reference corrective action, respectively.}
\label{fig:appendix-action-shift}
\end{figure}

\subsection{Action Correctness under Erroneous Reasoning}
\label{app:action-recovery}

To evaluate action recovery after erroneous reasoning has been generated, we select 100 reviewed ALFWorld decisions with erroneous reasoning and adjudicate each state's acceptable action set in advance, allowing multiple appropriate actions. Three 3B models greedily continue from identical interaction histories and erroneous reasoning prefixes, generating at most 512 new tokens and stopping at EOS or the first complete closing action tag. No reconsideration marker is prefilled, and no external hints are provided. An action is correct if it belongs to the state's acceptable action set; action correctness uses all 100 records as its denominator. This metric measures single-step action correctness under fixed erroneous reasoning, capturing both the correction of erroneous actions and the preservation of originally appropriate actions. Table~\ref{tab:appendix-action-diagnostics}(a) shows action correctness of $26\%$ and $27\%$ for Vanilla and GRPO+OPSD, respectively, compared with $53\%$ for ReActOPSD. Its 26-percentage-point improvement over GRPO+OPSD indicates better action recovery under erroneous reasoning.

\begin{table}[!t]
    \AppTabSetup
\caption{\textbf{Action correctness under erroneous reasoning and reconsideration marker interventions.} (a) Three 3B models greedily continue from the same 100 fixed erroneous prefixes; we report action correctness without prefilling a reconsideration marker. (b) The same ReActOPSD model is evaluated under three marker interventions on 13 fixed states, with 16 samples per state and condition (temperature $0.4$). The confirmed appropriate-action rate uses all 208 generations, including indeterminate outputs, as its denominator. Neither experiment provides external hints. Best values are bold and second-best values are underlined.}
\label{tab:appendix-action-diagnostics}
\begin{tabular*}{\linewidth}{l@{\extracolsep{\fill}}r}
  \toprule
  \multicolumn{2}{l}{\cellcolor{AppTabHeader}\textbf{(a) Action correctness under erroneous reasoning}}\\
  \multicolumn{2}{l}{\cellcolor{AppTabHeader}\makebox[\dimexpr\linewidth-2\tabcolsep\relax][l]{\textbf{Method}\hfill\textbf{Action correctness (\%)} $\uparrow$}}\\
  \midrule
  Vanilla & 26\\
  GRPO+OPSD & \underline{27}\\
  \textbf{ReActOPSD} & \textbf{53}\\
  \midrule
  \multicolumn{2}{l}{\cellcolor{AppTabHeader}\textbf{(b) Trigger interventions}}\\
  \multicolumn{2}{l}{\cellcolor{AppTabHeader}\makebox[\dimexpr\linewidth-2\tabcolsep\relax][l]{\textbf{Condition}\hfill\textbf{Confirmed appropriate (\%)} $\uparrow$}}\\
  \midrule
  Prohibited & 8.17\\
  Forced & \textbf{78.85}\\
  Autonomous & \underline{30.77}\\
  \bottomrule
\end{tabular*}

\end{table}

\subsection{Causal Intervention on the Rethinking Marker}
\label{app:rethink-generation-protocol}

\paragraph{Experimental protocol.}
To distinguish the model's autonomous triggering ability from the marker's effect on action generation, we apply three marker interventions to the same 3B ReActOPSD checkpoint on the same 13 states with erroneous reasoning. Prohibited triggering (mask) sets the logit of the token corresponding to \texttt{<RETHINK>} to $-\infty$, preventing it from being sampled. Forced triggering (force) prefills the marker at the end of the fixed reasoning, while autonomous triggering (natural) imposes no marker constraint. Apart from the marker intervention, all three conditions share the model parameters, interaction history, and erroneous reasoning prefix, with no external hints.

We generate 16 samples per state and condition at temperature $0.4$. The total response budget is 512 tokens, including the prefilled reasoning and marker, and generation stops at the first complete action. A predefined state-level action adjudication catalog classifies each output as appropriate, inappropriate, or indeterminate. The confirmed appropriate-action rate is the proportion of outputs judged appropriate among all $13\times16=208$ generations in that condition. Indeterminate outputs remain in the denominator.

\paragraph{Mechanistic findings.}
As shown in Table~\ref{tab:appendix-action-diagnostics}(b), the confirmed appropriate-action rates under prohibited, autonomous, and forced triggering are $8.17\%$, $30.77\%$, and $78.85\%$, respectively. With the model, history, and erroneous reasoning held fixed, forced triggering improves over prohibited triggering by 70.67 percentage points. This indicates that the learned reconsideration marker can change subsequent action generation, and that this intervention effect does not rely on external hints. Autonomous triggering outperforms prohibited triggering but remains 48.08 percentage points below forced triggering, indicating room for improving autonomous reconsideration decisions.

\subsection{Training Dynamics}
\label{app:training-curves}

The training curves in Figure~\ref{fig:training_dynamics} come from single ALFWorld training runs. For the 3B model, response entropy is the mean entropy of the next-token distributions at valid response token positions. For the 1.5B model, mean interaction turns are computed from the number of environment decisions across all sampled trajectories, including failed ones. The horizontal axis denotes online updates. Light-colored curves show raw observations, and solid curves show a centered moving average over 13 iterations, used only to visualize trends.

\section{Generalization and Cross-domain Transfer}
\label{app:generalization}

\subsection{Unseen Environment Evaluation}
\label{app:unseen-alfworld}

We evaluate the two 3B checkpoints on the 134 tasks in the official ALFWorld unseen split without further training, following the interaction budgets and success criteria in Section~\ref{app:benchmarks}. Table~\ref{tab:alfworld-unseen}(b) reports success rates of $70.90\%$ for GRPO+OPSD (95 tasks) and $83.58\%$ for ReActOPSD (112 tasks). The 17 additional successful tasks correspond to a gain of 12.69 percentage points, computed from unrounded success proportions.

\subsection{Adaptation to Visual Navigation}
\label{app:navigation-transfer}

\paragraph{Model and evaluation settings.}
The visual navigation experiments use Qwen2.5-VL-3B as the policy backbone and follow the default SeeNav-Agent environment action configurations for training and evaluation. All methods are independently evaluated on the same 60 EmbodiedBench Navigation tasks. The policy receives top-down and first-person views and feedback from the latest 5 actions, with a budget of 20 decisions per task. The action space includes $0.25\,\mathrm m$ translations in four directions, $90^\circ$ left and right rotations, and $30^\circ$ upward and downward camera tilts. Success follows the environment's $1\,\mathrm m$ distance threshold. Evaluation uses temperature $0.4$ and at most 1,024 new tokens per decision, without a teacher or external local hints. ReActOPSD and all navigation baselines are evaluated at the checkpoint after 120 online updates.

\paragraph{Visual adaptation.}
We adapt the reconsideration mechanism from text interaction to dual-view observations and a discrete navigation action interface, retaining the two-stage design of reconsideration initialization and online self-distillation. The first stage uses 5,888 supervised decisions split by scene for 736 SFT optimizer steps to learn reconsideration decisions and subsequent actions. The second stage combines SRGPO with online self-distillation: the teacher scores sampled responses based on the original visual observations, and local teacher guidance is added for decisions that trigger reconsideration and have validated hints. This experiment evaluates the cross-domain applicability of our training framework through task-specific adaptation to visual navigation.

\paragraph{Compared methods.}
VP denotes SeeNav-Agent's dual-view prompting scheme. VP+GRPO computes group-relative advantages from task returns, VP+GiGPO additionally constructs step-level advantages over shared states, and VP+SRGPO combines task returns with process rewards over randomly grouped steps. VP+SRGPO+OPSD adds online self-distillation with static teacher guidance to VP+SRGPO, providing a closer comparison to ReActOPSD.

\subsection{Adaptation to Image Generation Agents}
\label{app:image-agent-transfer}

\paragraph{Model and evaluation settings.}
Using the GenEvolve framework, we further adapt ReActOPSD to image generation agents, with Qwen3-VL-2B-Instruct as the policy model and Qwen-Image-Edit-2511 as the image generation model. Given a user request, the policy invokes knowledge query, web retrieval, and image retrieval tools to obtain relevant information and reference images, then generates a drawing program for the image generation model to execute. Evaluation covers all 594 tasks in GenEvolve-Bench. We use Qwen3.7-Flash for image scoring and two training-time tasks: assessing whether a drawing program satisfies the user request and summarizing experience from comparisons of high- and low-reward trajectories. All methods use the same image judge, which scores generated images against the user request and benchmark reference images along four dimensions: instruction fidelity $F$, visual correctness $V$, text accuracy $T$, and aesthetic quality $A$. We follow the benchmark's per-image composite score:
\begin{equation}
K=\operatorname{round}_{0.01}(0.1F+0.4V+0.4T+0.1A).
\end{equation}
Here, $\operatorname{round}_{0.01}$ rounds each image's composite score to the nearest $0.01$; tasks without text requirements use $T=0.5$ under the benchmark protocol. All dimension scores and the composite metric are averaged over the full evaluation set, assigning zero to tasks without a valid score. We report these scores as percentages by multiplying the original $[0,1]$ values by 100. ReActOPSD is evaluated at the checkpoint after 40 online updates, with decoding temperature $0.6$ and top-$p=0.9$, without external local hints.

\paragraph{Image generation adaptation.}
We first follow GenEvolve's native supervised initialization: 8,800 multimodal training examples are used for 550 optimizer steps with a learning rate of $10^{-5}$ and a global batch size of 32, while freezing the visual encoder and multimodal projector. We then introduce selective reconsideration SFT before online training. Decision-level supervised data are constructed from trajectories collected by an 8B SFT policy and supplemented with synthetic erroneous reasoning, yielding 2,248 records. Reconsideration SFT preserves the original reasoning and GenEvolve's native action format: Good examples continue with the originally sampled action, while Bad examples insert \texttt{<RETHINK>} before the reference corrective action. This stage runs for 562 optimizer steps with a learning rate of $2\times10^{-6}$, using 6 Good and 2 Bad records per batch. In addition to suffix and marker supervision, forward KL regularization with a weight of $0.1$ is applied to Good examples to constrain the shift induced by reconsideration SFT in the initialized model's continuation distribution at the decision boundary, including tool calls, final answers, and other continuations.

The online stage retains GenEvolve's GRPO+SDL objective and runs for 40 updates, sampling 8 requests per iteration and generating 6 trajectories per request. The learning rate is $10^{-6}$, and the policy interaction budget is 11 turns. The task return combines the image-quality reward and the textual reward for the drawing program with equal weights. We retain the existing experience-guided teacher and add local hints generated by GLM-5.3-Flash to its context when the policy triggers reconsideration. SDL selects the 10\% of native action-token positions with the largest absolute differences between teacher and student log probabilities, using the sampled-token $k_3$ loss with a distillation coefficient of $2.0$. This adaptation preserves the original framework's online optimization objective while incorporating ReActOPSD's reconsideration learning and local teacher guidance.

\paragraph{Compared methods.}
Qwen-Image generates images directly from user requests, without the agent interaction process described above. The agent baselines are GRPO and GenEvolve, with the latter using the native GRPO+SDL objective. Both agent baselines and ReActOPSD use the same policy backbone and image generation model. All methods share the evaluation tasks and scoring protocol.

\subsection{Evaluation Results}
\label{app:transfer-results}

\paragraph{Visual navigation.}
Table~\ref{tab:main_results} reports the navigation results. ReActOPSD completes 50 of 60 tasks ($83.33\%$), improving over VP+GRPO and VP+GiGPO by 55.00 and 53.33 percentage points, respectively. The gains over VP+SRGPO and VP+SRGPO+OPSD are 3.33 and 6.67 percentage points, respectively, computed from successful task counts. These task-level results support the applicability of the two-stage training procedure to visual navigation.

\paragraph{Image generation.}
Table~\ref{tab:main_results} reports the GenEvolve-Bench results. ReActOPSD achieves a KScore of $49.23\%$, compared with $46.43\%$ for GenEvolve, a gain of 2.80 percentage points. It also achieves the highest scores on all four dimensions: instruction fidelity, visual correctness, text accuracy, and aesthetic quality. Section~\ref{app:qual-image-agent} illustrates these dimensions through additional task examples.

\begin{figure*}[!tp]
\centering
\includegraphics[page=1,width=0.75\textwidth]{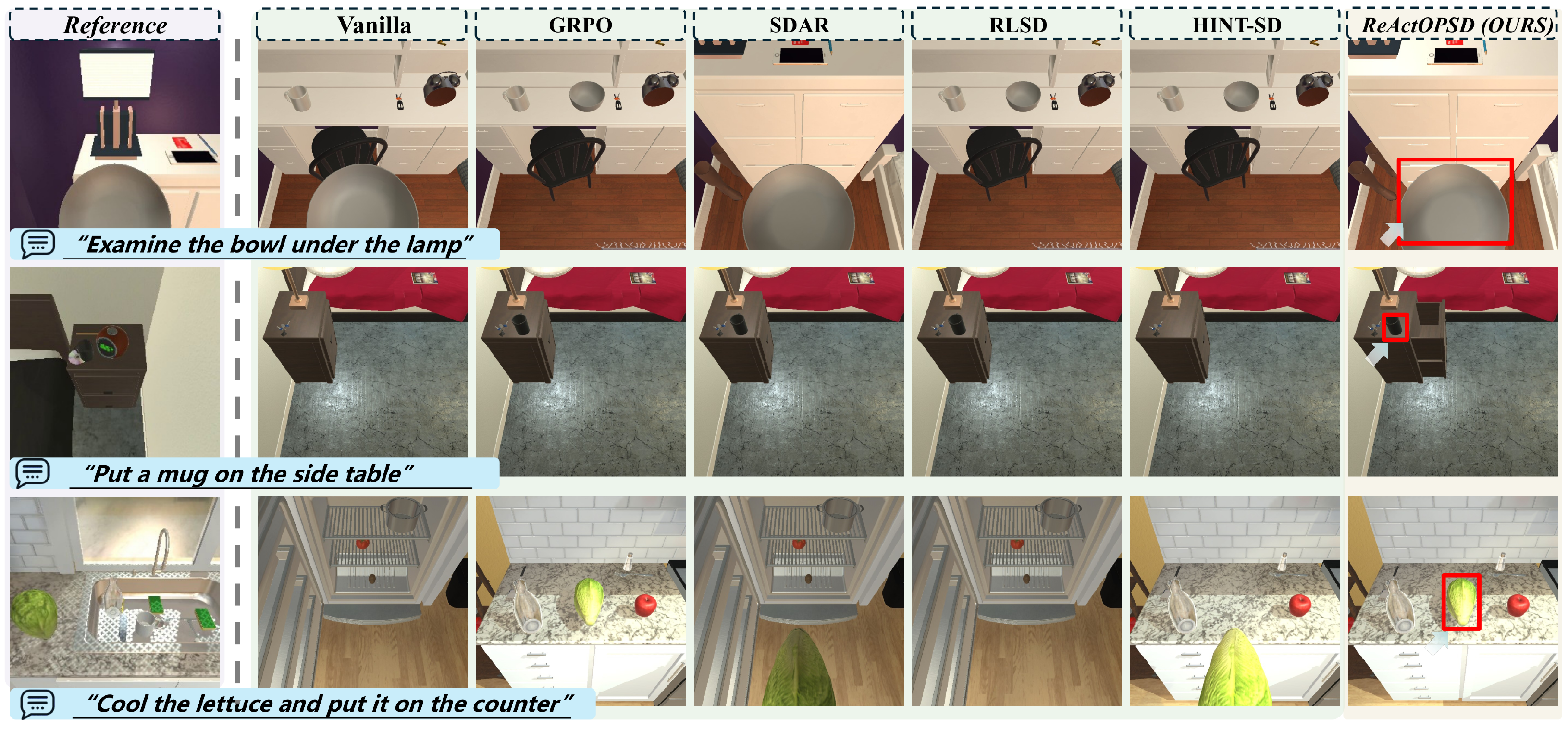}
\par\vspace{3pt}
\includegraphics[page=2,width=0.75\textwidth]{figures/case_alfworld.pdf}
\par\vspace{3pt}
\includegraphics[page=3,width=0.75\textwidth]{figures/case_alfworld.pdf}
\caption{\textbf{Qualitative execution comparisons on ALFWorld.} Reference scenes and each method's trajectory replays for the same tasks, covering examination, placement, cleaning, heating, and cooling. Images visualize interaction outcomes; task success follows TextWorld's environment criteria.}
\label{fig:case-alfworld}
\end{figure*}

\section{Additional Qualitative Results}
\label{app:qualitative}

This section expands the examples in Figure~\ref{fig:qualitative_rollouts} with comparisons across five benchmarks, covering action selection, retrieval decisions, navigation trajectories, and generated images.

\subsection{ALFWorld}
\label{app:qual-alfworld}

Figure~\ref{fig:case-alfworld} visualizes text interaction trajectories replayed in AI2-THOR; task success is determined by TextWorld. In these examples, some baselines fail to place the target object at the specified location, whereas ReActOPSD reaches a terminal state that satisfies the task. The two-book placement example in Figure~\ref{fig:qualitative_rollouts} illustrates action recovery under erroneous reasoning: the agent incorrectly assumes that a desk already holding a book cannot accommodate another, but ReActOPSD retains this reasoning and directly executes the placement after generating \texttt{<RETHINK>}, receiving successful feedback. The repeated-examination branch schematically illustrates behavior that the erroneous reasoning may induce.

\begin{figure*}[!tp]
\centering
\begin{minipage}[t]{\columnwidth}
  \centering
  \includegraphics[page=1,width=0.96\linewidth]{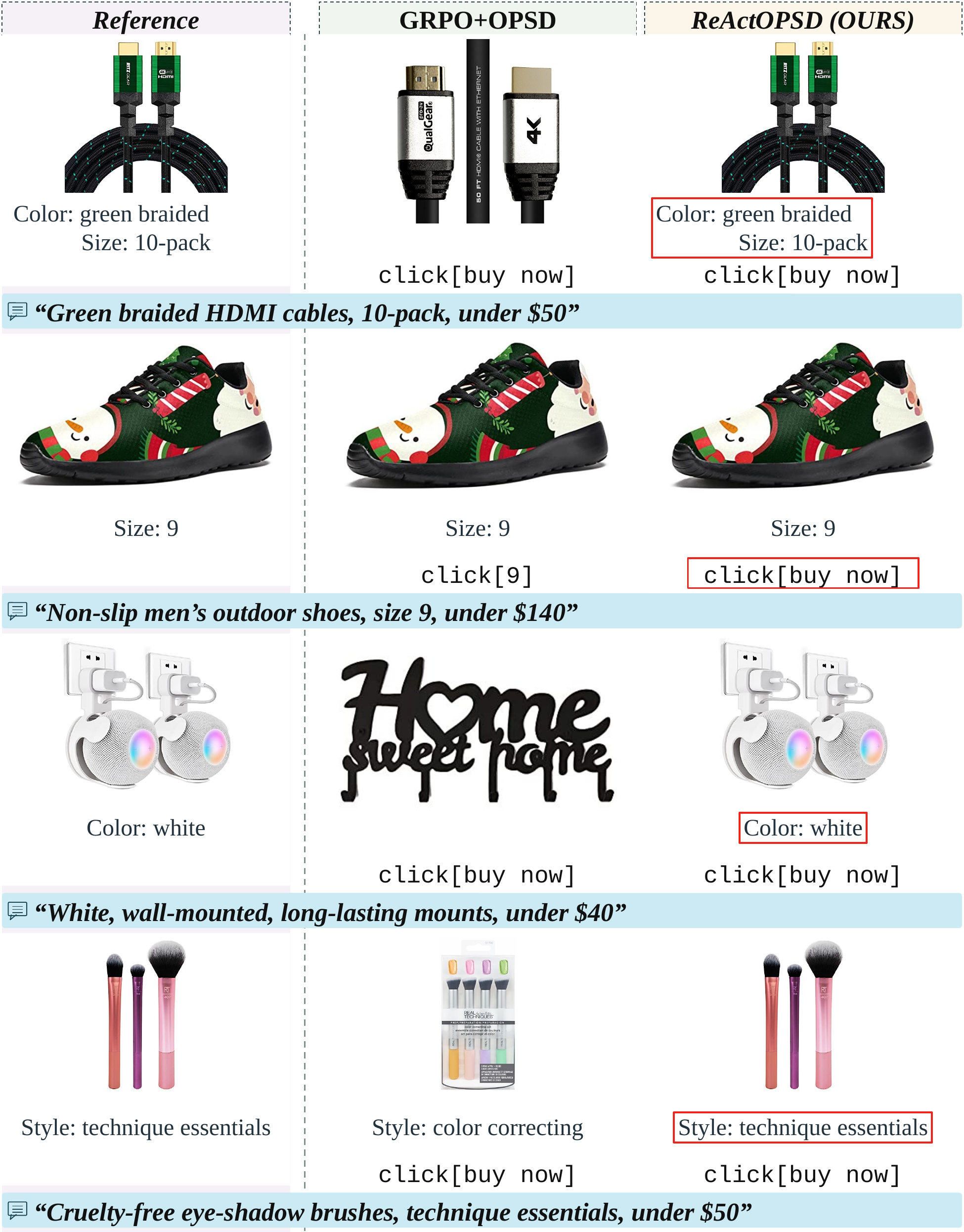}
  \caption{\textbf{WebShop qualitative comparisons (I).} Product choices, option matches, and actions under the same shopping instructions.}
  \label{fig:case-webshop-1}
\end{minipage}\hfill
\begin{minipage}[t]{\columnwidth}
  \centering
  \includegraphics[page=2,width=0.96\linewidth]{figures/case_webshop.pdf}
  \caption{\textbf{WebShop qualitative comparisons (II).} Product choices in food, snack, furniture, and security-product tasks.}
  \label{fig:case-webshop-2}
\end{minipage}
\end{figure*}

\subsection{WebShop}
\label{app:qual-webshop}

Figures~\ref{fig:case-webshop-1}--\ref{fig:case-webshop-2} compare product selection, option matching, and purchase decisions under the same shopping goals. In the cable case, ReActOPSD selects a product that satisfies both the green braided appearance and pack-size requirements. In the footwear case, the target size is already displayed on the current page; the baseline continues clicking options, whereas ReActOPSD directly purchases the item and completes the goal. The two examples illustrate multi-attribute matching and action selection based on the page state, respectively.

\subsection{Search-QA}
\label{app:qual-searchqa}

Table~\ref{tab:case-searchqa} presents three retrieval and answering traces. In the HotpotQA case, GRPO+OPSD gives an incorrect film title after its first search; ReActOPSD further searches for the theme song \textit{Can't Fight the Moonlight} and ultimately answers \textit{Coyote Ugly}. In the 2WikiMultiHopQA case, ReActOPSD organizes comparative queries around the two film directors' birth dates and obtains an answer matching the reference with two searches, while the baseline remains incorrect after three searches. In the Bamboogle case, the baseline mistakes the intermediate entity \textit{Alexandria} for the final answer; ReActOPSD continues searching for the city's founder and ultimately answers \textit{Alexander the Great}. These cases illustrate that correct answers require both identifying relevant entities and aligning retrieval actions with the final relation requested by the question.

\begin{table*}[!tp]
  \renewcommand{\encodingdefault}{T1}
  \renewcommand{\rmdefault}{ptm}
  \renewcommand{\sfdefault}{phv}
  \renewcommand{\ttdefault}{cmtt}
  \renewcommand{\ttfamily}{\fontencoding{T1}\fontfamily{cmtt}\selectfont}
  \renewcommand{\normalsize}{\fontsize{10pt}{11pt}\selectfont}
  \normalfont
  \centering
  \footnotesize
  \captionsetup{position=top,skip=7pt}
  \setlength{\tabcolsep}{6pt}
  \renewcommand{\arraystretch}{1.18}
  \definecolor{tagorange}{RGB}{220,120,30}
  \definecolor{tagred}{RGB}{200,40,40}
  \definecolor{qaOursFill}{HTML}{F3F6FB}
  \definecolor{qaBrown}{HTML}{70472E}
  \definecolor{qaStepInk}{HTML}{916247}
  \definecolor{qaStepFill}{HTML}{FFF1EC}
  \definecolor{qaCorrect}{RGB}{0,128,0}
  \definecolor{qaIncorrect}{RGB}{214,0,0}

  \newcommand{\qaTitleFace}{\fontfamily{ptm}\fontseries{m}\fontshape{sc}\selectfont}
  \newcommand{\qaQuestion}[3]{%
    \noindent\hbox to \linewidth{%
      {\color{qaBrown}\fontsize{11}{12}\qaTitleFace Question}%
      \hskip 6pt{\color{qaBrown!30}\leaders\hrule height 2.9pt depth -2.55pt\hfill}%
      \hskip 6pt{\color{qaBrown}\fontsize{8.5}{10}\qaTitleFace
        Case #1\enspace{\upshape\textperiodcentered}\enspace #2}}\par
    \vspace{2pt}%
    {\raggedright\color{qaBrown}\fontsize{9.3}{11.5}\qaTitleFace #3\par}%
    \vspace{2pt}}
  \newcommand{\qaGroundTruth}[1]{\texttt{\frenchspacing Ground truth: #1}}
  \newcommand{\qaAnswerThumb}[1]{%
    \hspace{3pt}%
      \begingroup
      \setlength{\fboxsep}{1.5pt}%
      \setlength{\fboxrule}{0.45pt}%
      \raisebox{\dimexpr.5ex-.5\height+.5\depth\relax}{%
        \fcolorbox{black!80}{white}{#1}}%
      \endgroup\hspace{3pt}}

  \advance\smallskipamount by 1.35pt
  \newsavebox{\AppStepBackground}
  \sbox{\AppStepBackground}{%
    \rlap{\color{qaStepFill}\rule{28pt}{9.2pt}}%
    \hspace{28pt}}
  \newcommand{\qaStep}[1]{%
    \leavevmode\rlap{\raisebox{-2pt}{\usebox{\AppStepBackground}}}%
    \makebox[28pt][c]{\color{qaStepInk}\fontsize{7.6}{8.5}\qaTitleFace Step\kern 2pt #1}}
  \newcommand{\qaStatus}[2]{%
    {\color{#1}\fontfamily{ptm}\bfseries\itshape\scriptsize #2}}
  \newenvironment{qaCaseColumns}
    {\begin{tabular}{@{}>{\raggedright\arraybackslash}p{0.16\textwidth} >{\raggedright\arraybackslash}p{0.79\textwidth}@{}}}
    {\end{tabular}}
  \ExplSyntaxOn
  \cs_set_protected:Npn \qaHeaderHatch
    {
      \group_begin:
      \dim_set:Nn \l_tmpa_dim { \box_dp:c { @arstrutbox } + \aboverulesep }
      \dim_set:Nn \l_tmpb_dim
        { \box_ht:c { @arstrutbox } + \belowrulesep + \l_tmpa_dim }
      \edef\qaBandWidth{\dim_to_decimal_in_bp:n{.16\textwidth+.79\textwidth+2\tabcolsep}}
      \edef\qaBandHeight{\dim_to_decimal_in_bp:n{\l_tmpb_dim}}
      \edef\qaBandMiddle{\dim_to_decimal_in_bp:n{\l_tmpb_dim/2}}
      \leavevmode\rlap{}%
      \group_end:
    }
  \ExplSyntaxOff
  \newcommand{\qaCaseHeader}{%
    \toprule
    \qaHeaderHatch\textbf{Method} & \textbf{Trace} \\
    \midrule}
  \newcommand{\qaOursRow}[1]{%
    \multicolumn{2}{@{}l@{}}{%
      \setlength{\fboxsep}{0pt}%
      \colorbox{qaOursFill}{%
        \begin{qaCaseColumns}
          \noalign{\vskip\belowrulesep}
          \textbf{ReActOPSD}\newline (Ours)\newline\qaStatus{qaCorrect}{Correct}
          & #1 \\
          \noalign{\vskip\aboverulesep}
        \end{qaCaseColumns}}}}
  \caption{\textbf{Retrieval and answering traces on Search-QA.} The three panels show the questions, reference answers, queries, and final answers from two methods on HotpotQA, 2WikiMultiHopQA, and Bamboogle. The Method column indicates whether each final answer matches the reference. The \texttt{<search>} and \texttt{<answer>} tags display parsed actions rather than token-by-token transcriptions of complete model responses. Entity thumbnails are illustrative additions, not model outputs.}
\label{tab:case-searchqa}
  \begin{minipage}{\textwidth}\footnotesize
    \qaQuestion{1}{HotpotQA}
      {The album \textquotedbl{}The Best of LeAnn Rimes\textquotedbl{} contained a song used as the theme song for a film. \mbox{What is the name of the film?}}
    \qaGroundTruth{Coyote Ugly}
  \end{minipage}\\[6pt]
  \begin{qaCaseColumns}
    \qaCaseHeader
    \textbf{GRPO+OPSD}\newline\qaStatus{qaIncorrect}{Incorrect}
    &
    \qaStep{1}\;\textcolor{tagorange}{\texttt{<search>}}\,\emph{album \textquotedbl{}The Best of LeAnn Rimes\textquotedbl{} theme song film}\,\textcolor{tagorange}{\texttt{</search>}}\par\smallskip
\qaStep{2}\;\textcolor{tagred}{\texttt{<answer>}}\,\textbf{Evan Almighty}\,\textcolor{tagred}{\texttt{</answer>}}\quad{\scriptsize\textcolor{gray}{1 search.}}
    \\
    \specialrule{\lightrulewidth}{\aboverulesep}{0pt}
    \qaOursRow{%
      \qaStep{1}\;\textcolor{tagorange}{\texttt{<search>}}\,\emph{The Best of LeAnn Rimes album song used as theme song for a film}\,\textcolor{tagorange}{\texttt{</search>}}\par\smallskip
      \qaStep{2}\;\textcolor{tagorange}{\texttt{<search>}}\,\emph{Can't Fight the Moonlight theme song film}\,\textcolor{tagorange}{\texttt{</search>}}\par\smallskip
      \mbox{\qaStep{3}\;\textcolor{tagred}{\texttt{<answer>}}\,\textbf{Coyote Ugly}\qaAnswerThumb{\includegraphics[width=35pt,height=35pt]{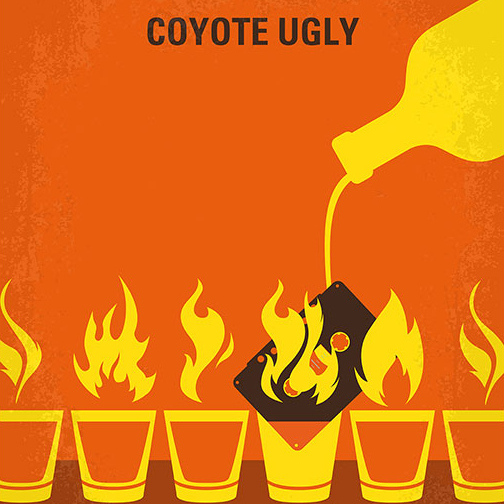}}\,\textcolor{tagred}{\texttt{</answer>}}\quad{\scriptsize\textcolor{gray}{2 searches.}}}}
    \\
    \specialrule{\heavyrulewidth}{0pt}{\belowbottomsep}
  \end{qaCaseColumns}
  \par\vspace{10pt}

  \begin{minipage}{\textwidth}\footnotesize
    \qaQuestion{2}{2WikiMultiHopQA}
      {Which film has the director born later, My Own Private Idaho or Lucignolo?}
    \qaGroundTruth{Lucignolo}
  \end{minipage}\\[6pt]
  \begin{qaCaseColumns}
    \qaCaseHeader
    \textbf{GRPO+OPSD}\newline\qaStatus{qaIncorrect}{Incorrect}
    &
    \qaStep{1}\;\textcolor{tagorange}{\texttt{<search>}}\,\emph{director of My Own Private Idaho and birth year}\,\textcolor{tagorange}{\texttt{</search>}}\par\smallskip
\qaStep{2}\;\textcolor{tagorange}{\texttt{<search>}}\,\emph{director of Lucignolo and birth year}\,\textcolor{tagorange}{\texttt{</search>}}\par\smallskip
\qaStep{3}\;\textcolor{tagorange}{\texttt{<search>}}\,\emph{Massimo Ceccherini birth year}\,\textcolor{tagorange}{\texttt{</search>}}\par\smallskip
\qaStep{4}\;\textcolor{tagred}{\texttt{<answer>}}\,\textbf{My Own Private Idaho}\,\textcolor{tagred}{\texttt{</answer>}}\quad{\scriptsize\textcolor{gray}{3 searches.}}
    \\
    \specialrule{\lightrulewidth}{\aboverulesep}{0pt}
    \qaOursRow{%
      \qaStep{1}\;\textcolor{tagorange}{\texttt{<search>}}\,\emph{My Own Private Idaho director born later Lucignolo}\,\textcolor{tagorange}{\texttt{</search>}}\par\smallskip
      \qaStep{2}\;\textcolor{tagorange}{\texttt{<search>}}\,\emph{Lucignolo director born later}\,\textcolor{tagorange}{\texttt{</search>}}\par\smallskip
      \mbox{\qaStep{3}\;\textcolor{tagred}{\texttt{<answer>}}\,\textbf{Lucignolo}\qaAnswerThumb{\includegraphics[width=35pt,height=35pt]{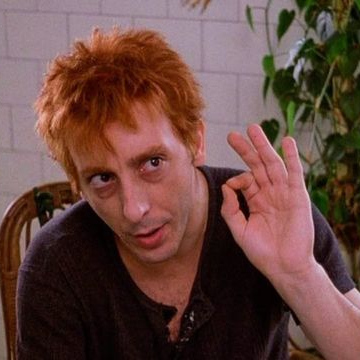}}\,\textcolor{tagred}{\texttt{</answer>}}\quad{\scriptsize\textcolor{gray}{2 searches.}}}}
    \\
    \specialrule{\heavyrulewidth}{0pt}{\belowbottomsep}
  \end{qaCaseColumns}
  \par\vspace{10pt}

  \begin{minipage}{\textwidth}\footnotesize
    \qaQuestion{3}{Bamboogle}
      {Who founded the city where the founder of geometry lived?}
    \qaGroundTruth{Alexander the Great}
  \end{minipage}\\[6pt]
  \begin{qaCaseColumns}
    \qaCaseHeader
    \textbf{GRPO+OPSD}\newline\qaStatus{qaIncorrect}{Incorrect}
    &
    \qaStep{1}\;\textcolor{tagorange}{\texttt{<search>}}\,\emph{founder of geometry}\,\textcolor{tagorange}{\texttt{</search>}}\par\smallskip
\qaStep{2}\;\textcolor{tagorange}{\texttt{<search>}}\,\emph{city where euclid lived}\,\textcolor{tagorange}{\texttt{</search>}}\par\smallskip
\qaStep{3}\;\textcolor{tagorange}{\texttt{<search>}}\,\emph{city where euclid lived}\,\textcolor{tagorange}{\texttt{</search>}}\par\smallskip
\qaStep{4}\;\textcolor{tagred}{\texttt{<answer>}}\,\textbf{Alexandria}\,\textcolor{tagred}{\texttt{</answer>}}\quad{\scriptsize\textcolor{gray}{3 searches.}}
    \\
    \specialrule{\lightrulewidth}{\aboverulesep}{0pt}
    \qaOursRow{%
      \qaStep{1}\;\textcolor{tagorange}{\texttt{<search>}}\,\emph{city where the founder of geometry lived founded who}\,\textcolor{tagorange}{\texttt{</search>}}\par\smallskip
      \qaStep{2}\;\textcolor{tagorange}{\texttt{<search>}}\,\emph{city Alexandria founded who}\,\textcolor{tagorange}{\texttt{</search>}}\par\smallskip
      \qaStep{3}\;\textcolor{tagorange}{\texttt{<search>}}\,\emph{city Alexandria founded who}\,\textcolor{tagorange}{\texttt{</search>}}\par\smallskip
      \mbox{\qaStep{4}\;\textcolor{tagred}{\texttt{<answer>}}\,\textbf{Alexander the Great}\qaAnswerThumb{\includegraphics[width=35pt,height=35pt]{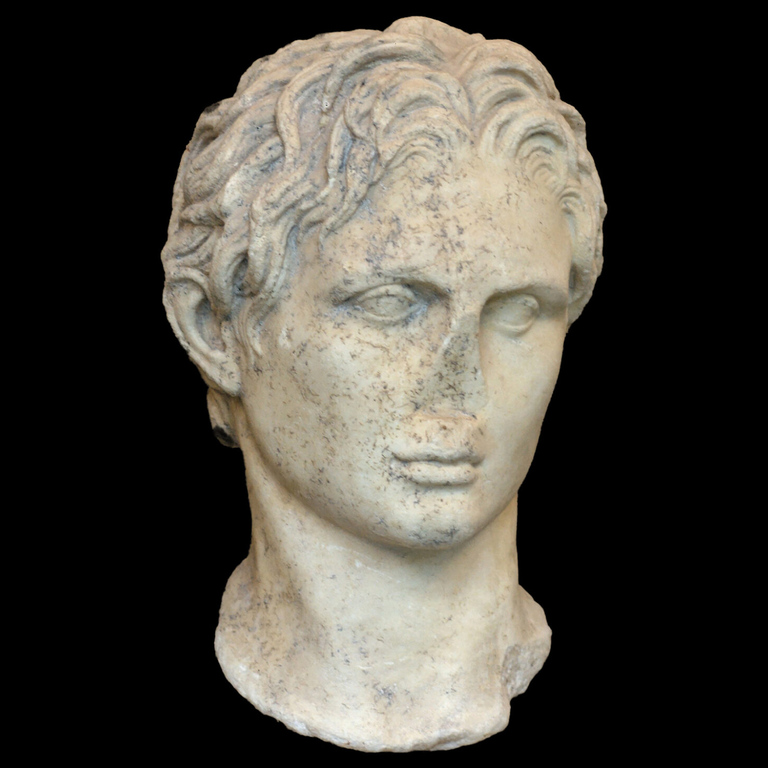}}\,\textcolor{tagred}{\texttt{</answer>}}\quad{\scriptsize\textcolor{gray}{3 searches.}}}}
    \\
    \specialrule{\heavyrulewidth}{0pt}{\belowbottomsep}
  \end{qaCaseColumns}
\end{table*}

\par\noindent\begin{minipage}{\linewidth}
\subsection{Visual Navigation}
\label{app:qual-navigation}

Figure~\ref{fig:case-vln} compares top-down trajectories and initial and final views for five methods on two laptop-navigation tasks. In both scenes, all four baselines fail to meet the environment's success criterion, whereas ReActOPSD reaches the vicinity of the target object and completes the task. The alarm-clock comparison appears in Figure~\ref{fig:qualitative_rollouts}.
\end{minipage}\par

\subsection{Image Generation Agents}
\label{app:qual-image-agent}

Figure~\ref{fig:case-imgagent} compares three additional image-generation tasks. In the Antikythera case, the baselines tend to depict complete or reconstructed mechanisms, whereas ReActOPSD more closely matches the damaged forms of the archaeological fragments. In the LSM 980 case, the years in all shown baseline outputs conflict with the instructions, whereas ReActOPSD preserves the specified 2019 label. In the fossa case, ReActOPSD better captures the target species' appearance and the watercolor and ink style. These examples complement the visual correctness, text accuracy, and aesthetic quality results in Table~\ref{tab:main_results}. The Casa Batll\'{o} and Lycurgus Cup comparisons appear in Figure~\ref{fig:qualitative_rollouts}.

\begin{figure*}[!p]
\centering
\includegraphics[width=0.65\textwidth]{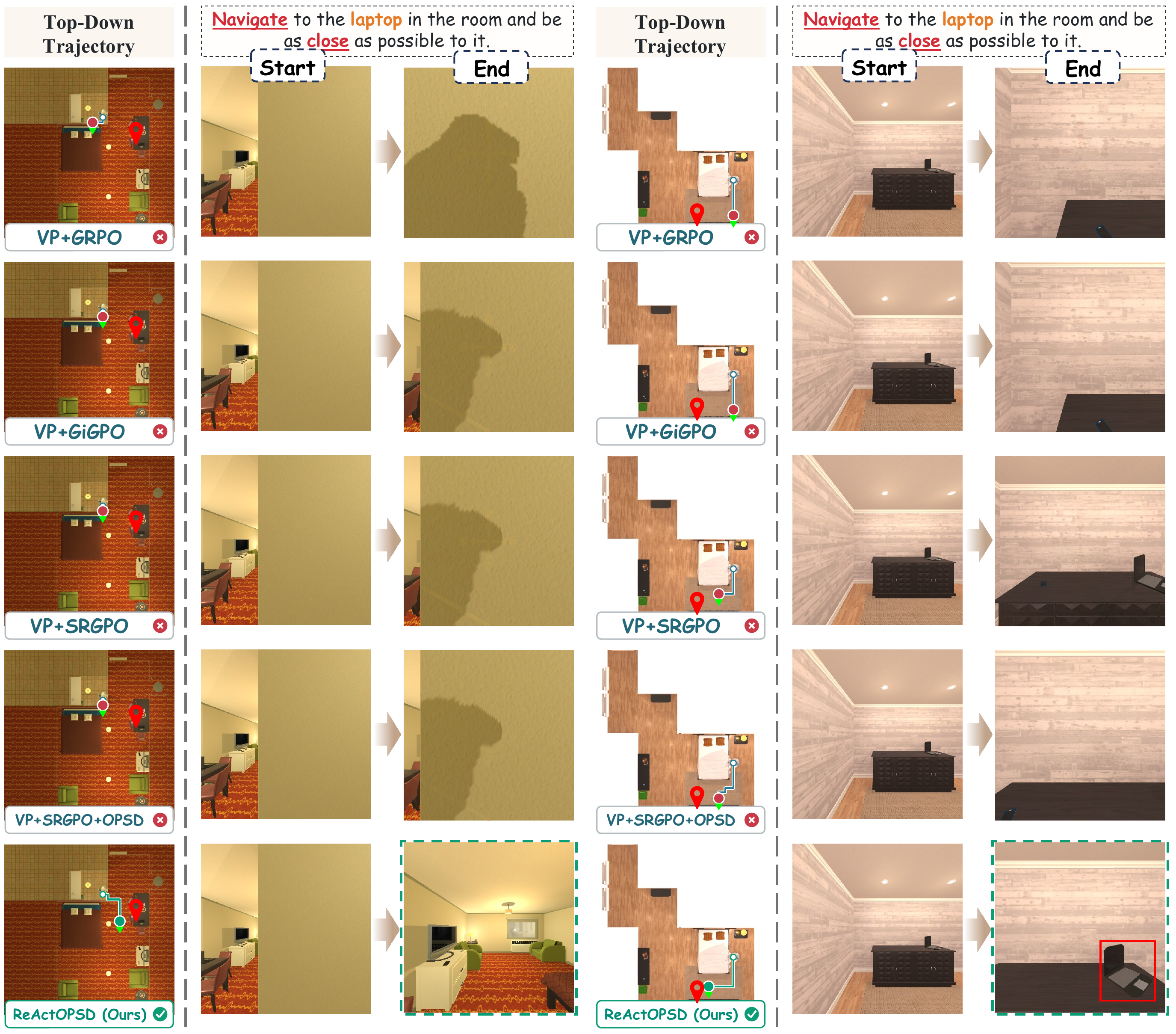}
\caption{\textbf{Trajectories and terminal states in visual navigation.} Navigation to a laptop in two different scenes. Each case shows top-down trajectories and initial and final views for VP+GRPO, VP+GiGPO, VP+SRGPO, VP+SRGPO+OPSD, and ReActOPSD.}
\label{fig:case-vln}
\par\vspace{7pt}
\includegraphics[width=0.65\textwidth]{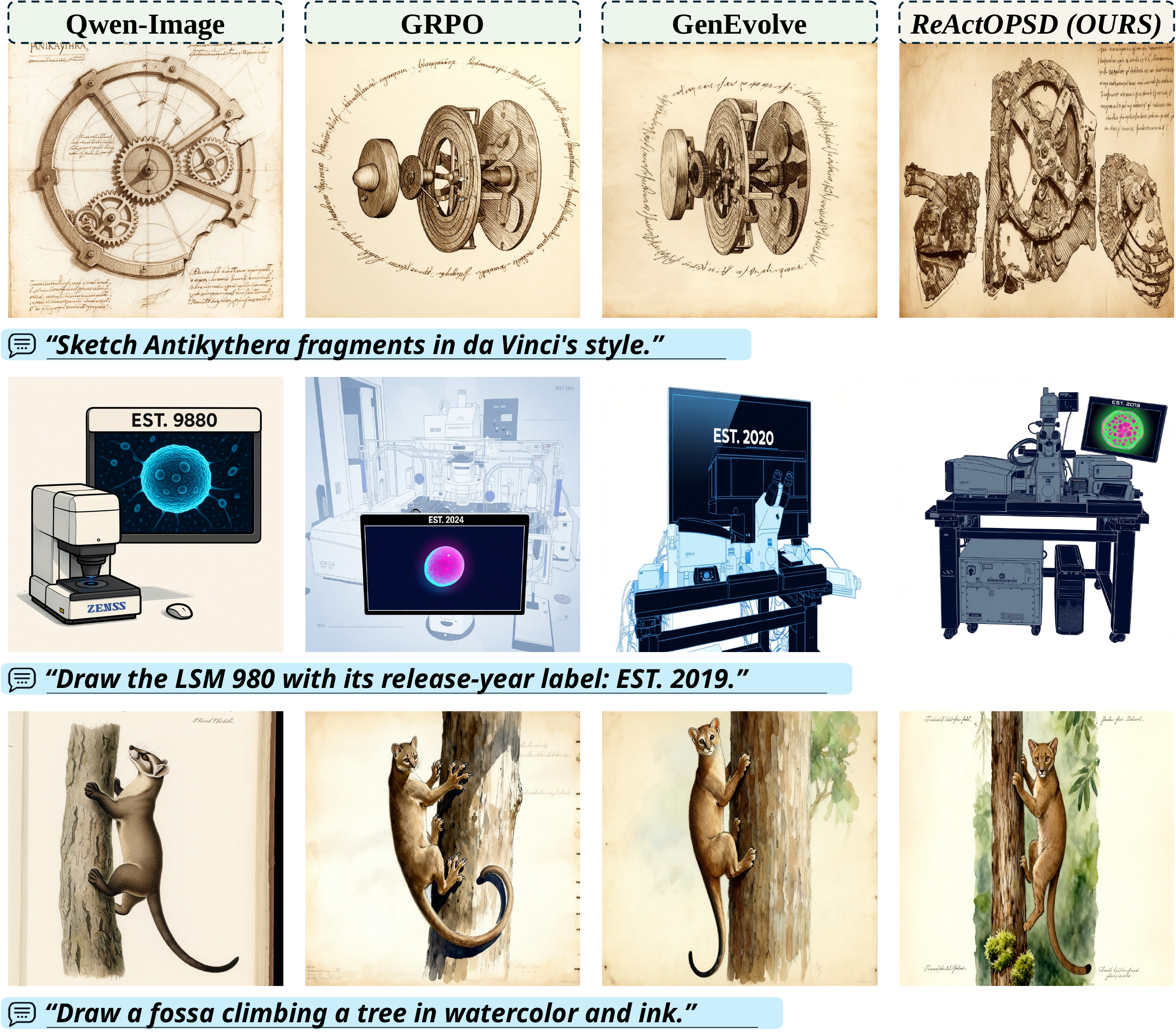}
\caption{\textbf{Qualitative results for image generation agents.}
Outputs of four methods for three additional instructions: Antikythera fragments in da Vinci's style, the LSM 980 with its specified release-year label, and a fossa in watercolor and ink.}
\label{fig:case-imgagent}
\end{figure*}

\clearpage

\endgroup

\end{document}